\documentclass{article}
\usepackage{iclr2027_conference,times}
\iclrfinalcopy
\usepackage[utf8]{inputenc}
\usepackage[T1]{fontenc}
\usepackage{amsmath}
\usepackage{graphicx}
\usepackage{float}
\usepackage{wrapfig}
\usepackage[protrusion=false]{microtype}
\usepackage{tikz}
\usetikzlibrary{arrows.meta}
\usepackage{hyperref}
\usepackage{url}
\hypersetup{
  hidelinks,
  pdftitle={Thinking Fast When You Have No Time: Training Reasoning LLMs Under Time Constraints},
  pdfauthor={Devesh Maheshwari, Nicholas E. Corrado, Josiah P. Hanna}
}

\title{Thinking Fast When You Have No Time:\\
Training Reasoning LLMs\\
Under Time Constraints}
\author{%
  Devesh Maheshwari, Nicholas E. Corrado \& Josiah P. Hanna\\
  University of Wisconsin--Madison\\
  \texttt{\href{mailto:dmaheshwar22@wisc.edu}{dmaheshwar22@wisc.edu},
          \href{mailto:ncorrado@wisc.edu}{ncorrado@wisc.edu},
          \href{mailto:jphanna@cs.wisc.edu}{jphanna@cs.wisc.edu}}\\
  Correspondence: \texttt{\href{mailto:deveshmaheshwari25@gmail.com}{deveshmaheshwari25@gmail.com}}%
}

\begin{document}
\maketitle
\begin{abstract}
Reasoning language models achieve strong accuracy by generating
long chain-of-thought (CoT) traces, but these traces dominate inference
cost. Prior work reduces this cost using explicit mechanisms such as
length penalties, early-exit mechanisms, or distilled shorter traces that
constrain output length. In this work, we hypothesize that shorter
responses can emerge implicitly from the structure of the
training environment by grouping multiple questions into a single prompt together
under a shared response budget (measured in response tokens) without any
explicit length-based objective. We test this hypothesis by post-training
language models using reinforcement learning to solve multi-question
quizzes. We construct GSM8K-Quiz, Math-Quiz, and SVAMP-Quiz by grouping
questions from established datasets into five-question prompts.
Crucially, the budget is not uniformly enforced for each question, so the policy is
free to spend more reasoning on harder questions and less on easier
ones without any explicit difficulty supervision. We train Qwen2.5-Math-1.5B-Instruct with proximal policy optimization (PPO),
separately on GSM8K-Quiz and Math-Quiz. \emph{In quiz evaluation}, under shared
response budgets, the quiz-trained PPO policies use about 50\% fewer tokens than the
base instruct model on GSM8K-Quiz and 35\% fewer on Math-Quiz, with comparable
accuracy. \emph{In standard single-question evaluation}, the efficiency gains
persist: on the GSM8K test set, quiz-trained policies use 9--10\% fewer tokens
than PPO policies trained on single questions, again with comparable accuracy.
Our results demonstrate that training in an environment with
implicit time pressure can be sufficient to induce compute-efficient
reasoning strategies.
Code is available at \url{https://github.com/Devesh-Maheshwari/quiz-rl}.

\end{abstract}
\section{Introduction}
\label{sec:intro}

Humans adapt how they deliberate to the time pressure and demands of
the decisions they face~\citep{klein1993recognition}. Imagine taking a
math test with a strict time limit: answering easy questions
quickly leaves more time to work through difficult ones. The aim is
not simply to think less, but to spend limited reasoning time where
it is most useful. In this paper, we study whether a shared response budget can
encourage a similar allocation of reasoning in language models.
Since language models generate one token at a time, generating more tokens
generally takes more time. We therefore use the shared response budget as
a proxy for the time available to answer the questions.

Recent models such as DeepSeek-R1 and
Qwen2.5-Math~\citep{deepseek2025r1,yang2024qwen25math}
show strong reasoning capabilities by generating long chains of thought. Each
additional token adds to the cost of answering a question. Existing
approaches control this cost through length-aware training objectives,
such as L1~\citep{aggarwal2025l1}, or inference-time controls, such as
budget forcing~\citep{s1budget}. However, reducing the average response length alone does not necessarily mean that a model is allocating more reasoning to harder problems.
Taking inspiration from human reasoning under time pressure, we ask
whether a shared response budget during training can encourage such allocation:

\begin{center}
\emph{Can training under a shared response budget induce
difficulty-sensitive allocation of reasoning across problems,
without any explicit length-based reward?}
\end{center}

To answer this question, we introduce \emph{quiz-format reinforcement learning (RL)}, which packs
multiple math problems into a single prompt and rewards the model for the
number of correct answers. The response budget applies to the whole
quiz, so tokens spent on one question are unavailable for the next,
giving the model a reason to
shorten some responses while spending more on others. The reward
contains no explicit length penalty, and training supplies neither difficulty
labels nor target lengths for individual answers. The shared response budget nevertheless creates implicit pressure to use tokens efficiently.
This training environment lets us study whether correctness-driven learning under a common
constraint produces selective allocation rather than uniform compression.

We construct three quiz-format datasets from existing questions:
GSM8K-Quiz, Math-Quiz, and SVAMP-Quiz. We train quiz policies separately
on GSM8K-Quiz and Math-Quiz, each starting from the
Qwen2.5-Math-1.5B-Instruct base model. We use SVAMP-Quiz only for evaluation.
Our experiments focus on math questions and models with 1.5B to 3B parameters.
Using proximal policy optimization (PPO), quiz training reduces mean
response length relative to the base model by about 50\% on GSM8K-Quiz
and 35\% on Math-Quiz, while maintaining mean quiz accuracy under the
same shared response budgets.
The token savings also transfer to standard single-question evaluation.
On GSM8K, quiz-trained Qwen policies use approximately 9--10\% fewer
response tokens than their single-question-trained counterparts while
maintaining comparable observed accuracy
(Section~\ref{sec:exp:single-question}).
The reduction in response length also transfers to SVAMP-Quiz.

In summary, our paper makes three contributions:
\begin{itemize}
\item \textbf{A training environment with a shared response budget.}
We introduce quiz-format RL as an environment-design approach for training
efficient reasoning, making token allocation part of a correctness-only
learning problem rather than specifying how long individual answers
should be.
\item \textbf{Evidence for difficulty-sensitive allocation.}
In controlled question arrangements, quiz-trained PPO policies spend
more tokens on questions that the base model finds harder, even after
accounting for question position.
\item \textbf{An evaluation of efficiency and transfer.}
Under shared response budgets, quiz training reduces token use with
comparable or higher mean quiz accuracy than single-question training
in our main comparisons. We also evaluate token savings and accuracy
on original single-question benchmarks and other quiz datasets.
\end{itemize}

\section{Related Work}
\label{sec:related}

We review methods for controlling reasoning length and allocating
computation, followed by related work on RL and supervised reasoning.

\paragraph{Efficient and length-controlled reasoning.}
Recent work studies how to reduce reasoning cost while retaining
accuracy. L1~\citep{aggarwal2025l1} trains models to follow
prompt-specified length constraints through length-aware rewards.
L1-Exact penalizes deviations from a requested token length, whereas
L1-Max uses a soft maximum-length objective that permits shorter
responses and rewards length-aware correctness.
\citet{arora2025efficient} introduce length-regularized reinforcement
learning to reduce unnecessary computation while retaining longer
reasoning where needed. These methods study efficiency primarily
through individual-question responses.
Batch prompting~\citep{cheng2023batch} packs several questions into a
single prompt so that one model call answers all of them at inference
time, without any training. Our quiz format builds on this idea:
evaluating the base model on quizzes corresponds to batch prompting,
and our contribution is to train in this format. We post-train the
model with RL under a shared response budget, so multiple questions
compete for the same tokens.
We investigate whether this competition can induce
difficulty-sensitive token allocation using correctness-only rewards,
without an explicit length penalty.
Quiz training also reduces token use on individual GSM8K questions
relative to single-question PPO and GRPO training
(Section~\ref{sec:exp:single-question}).

\paragraph{Token budgets and adaptive computation.}
ThinkPrune~\citep{hou2025thinkprune} trains with progressively tighter
response limits, assigning zero reward when truncation prevents a
correct answer from being extracted. It therefore provides a close
precedent for learning shorter responses through a hard cap rather
than an additive length penalty. We instead use a shared response budget
across multiple questions, so spending tokens on one question
can displace answers to others.
S1~\citep{s1budget} combines supervised fine-tuning on reasoning
traces with inference-time budget forcing that terminates or extends
the thinking process, while \citet{snell24scaling} study compute
allocation that depends on prompt difficulty. We study allocation
\emph{within a multi-question response}, learned during training
without per-question difficulty labels or individual length targets.

\paragraph{Reinforcement learning and supervised reasoning.}
DeepSeek-R1 and
Qwen2.5-Math demonstrate the role of RL
in mathematical reasoning. T\"ulu 3~\citep{tulu3} includes RL with
verifiable rewards in an open post-training recipe, and
\citet{yeo2025demystifying} examine how supervised initialization,
reward design, and training compute affect long-chain reasoning.
The design of the length reward also matters:
\citet{dai2025stable} adapt length penalties to the correctness rate
within a sampled group, and \citet{lee2026beyond} combine correct-only
brevity rewards with adaptive controls to address training collapse.
We use PPO~\citep{schulman2017ppo} and
group relative policy optimization (GRPO)~\citep{shao2024deepseekmath}; the change is to the training
environment, not the optimization algorithm. Because supervised
learning can also teach a multi-answer format, our comparisons include
direct-answer and chain-of-thought supervised controls to distinguish
format adaptation from learning under a shared response budget.

\section{Quiz-Format RL: Method and Setup}
\label{sec:method}

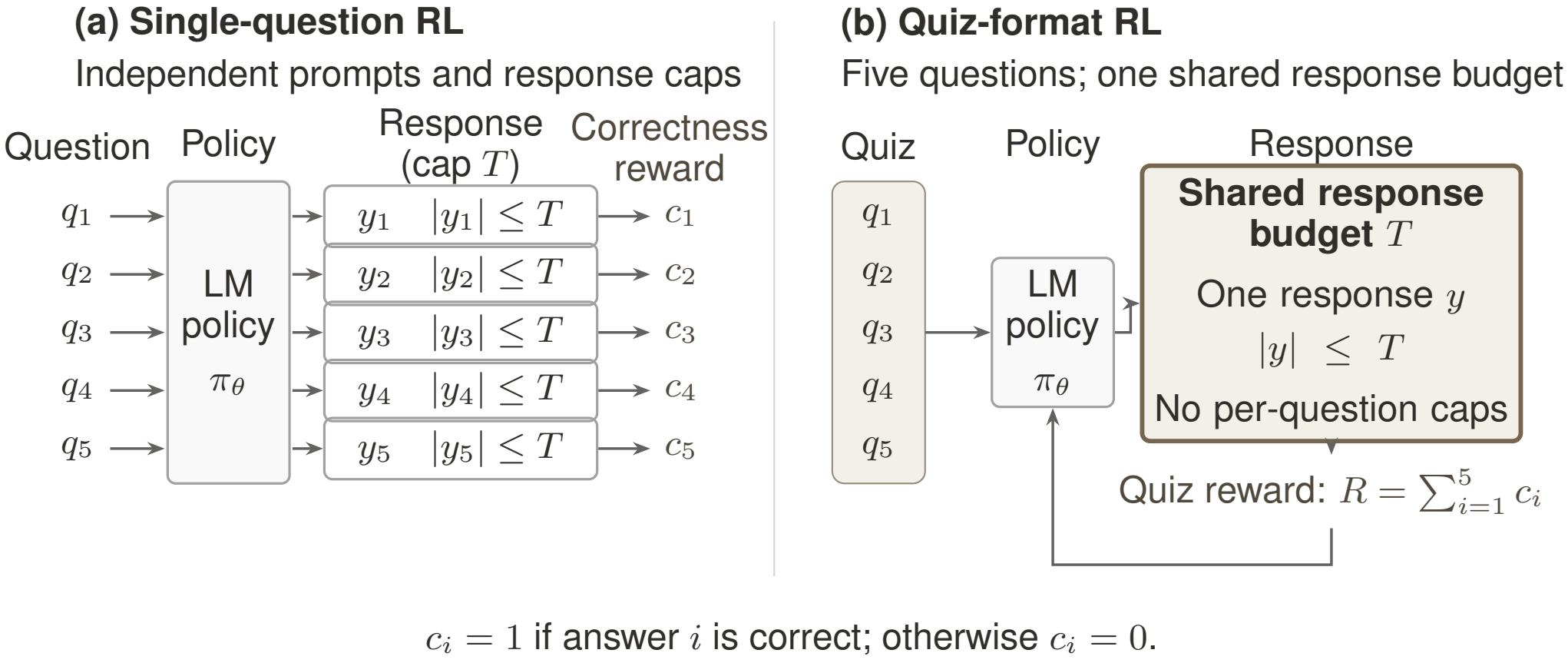
\begin{figure}[htbp]
\centering
\begingroup
\definecolor{quizink}{HTML}{302E2B}
\definecolor{quizaccent}{HTML}{76654F}
\definecolor{quizpale}{HTML}{F3F0EA}
\definecolor{quizreward}{HTML}{50483D}
\begin{tikzpicture}[
  font=\sffamily\footnotesize, text=quizink,
  card/.style={draw=quizink!45, rounded corners=2pt, line width=0.6pt,
    align=center, inner sep=3pt},
  flow/.style={-{Stealth[length=1.5mm]}, draw=quizink!75, line width=0.65pt}
]
\node[anchor=west, font=\sffamily\small\bfseries] at (0,1.05)
  {(a) Single-question RL};
\node[anchor=west] at (0,0.6) {Independent prompts and response caps};
\node[align=center] at (0.15,0) {Question};
\node at (1.45,0) {Policy};
\node[align=center] at (3.45,0) {Response\\(cap $T$)};
\node[align=center, text=quizreward] at (5.25,0) {Correctness\\reward};
\node[card, fill=quizink!3, minimum width=1.05cm,
  minimum height=2.6cm] (singlepolicy) at (1.45,-1.6)
  {LM\\policy\\[3pt] $\pi_{\theta}$};
\foreach \i in {1,...,5} {
  \pgfmathsetmacro{\rowy}{-0.6-(\i-1)*0.5}
  \node at (0.15,\rowy) {$q_{\i}$};
  \draw[flow] (0.43,\rowy) -- (0.9,\rowy);
  \node[card, minimum width=2.35cm, minimum height=0.39cm]
    (singleout\i) at (3.45,\rowy) {$y_{\i}$\quad $|y_{\i}|\leq T$};
  \draw[flow] (2.0,\rowy) -- (singleout\i.west);
  \node[text=quizreward] (singlescore\i) at (5.35,\rowy) {$c_{\i}$};
  \draw[flow] (singleout\i.east) -- (singlescore\i.west);
}

\draw[quizink!20] (6.15,1.08) -- (6.15,-3.7);
\node[anchor=west, font=\sffamily\small\bfseries]
  at (6.6,1.05) {(b) Quiz-format RL};
\node[anchor=west] at (6.6,0.6) {Five questions; one shared response budget};
\node at (7.05,0) {Quiz};
\node at (8.55,0) {Policy};
\node at (10.95,0) {Response};
\draw[rounded corners=3pt, draw=quizaccent!75, fill=quizpale]
  (6.65,-0.3) rectangle (7.45,-2.9);
\foreach \i in {1,...,5} {
  \pgfmathsetmacro{\rowy}{-0.6-(\i-1)*0.5}
  \node at (7.05,\rowy) {$q_{\i}$};
}
\node[card, fill=quizink!3, minimum width=1.05cm,
  minimum height=1.05cm] (quizpolicy) at (8.55,-1.6)
  {LM\\policy\\[3pt] $\pi_{\theta}$};
\draw[flow] (7.45,-1.6) -- (quizpolicy.west);
\node[card, draw=quizaccent, line width=1.1pt, fill=quizpale,
  text width=3.05cm, minimum height=1.8cm] (quizout) at (10.95,-1.35)
  {\textbf{Shared response\\budget $T$}\\[5pt]
   One response $y$\\[3pt]
   $|y|\leq T$\\[5pt]
   No per-question caps};
\draw[flow] (quizpolicy.east) -- (9.22,-1.6) -- (9.22,-1.35)
  -- (quizout.west);
\node[text=quizreward] (quizscore) at (10.95,-2.97)
  {Quiz reward: $R=\sum_{i=1}^{5}c_i$};
\draw[flow] (quizout.south) -- (quizscore.north);
\draw[flow] (quizscore.south) -- (10.95,-3.6)
  -- (8.55,-3.6) -- (quizpolicy.south);
\node[anchor=north] at (6.3,-3.97)
  {$c_i=1$ if answer $i$ is correct; otherwise $c_i=0$.};
\end{tikzpicture}
\endgroup
\caption{\textbf{Single-question and quiz-format training.}
Left: each question has a separate response cap of $T$ tokens.
Right: five questions use a shared response budget of $T$ tokens.
Boxes indicate budget limits, not measured response lengths.
LM denotes a language model, with generation policy $\pi_\theta$.}
\label{fig:quiz-environment}
\end{figure}

In quiz-format RL, a \emph{shared response budget} limits the total number
of generated response tokens across all questions in a quiz (Figure~\ref{fig:quiz-environment}).
Our goal is to train the policy to
allocate this budget across questions without difficulty labels or per-question target lengths.
The model architecture and RL algorithms are unchanged.

\subsection{Quiz-format dataset construction}
\label{sec:dataset}

We construct \textbf{GSM8K-Quiz}, \textbf{Math-Quiz}, and
\textbf{SVAMP-Quiz} by grouping existing questions into quiz prompts.
GSM8K-Quiz uses grade-school word problems from GSM8K~\citep{cobbe2021gsm8k}.
Math-Quiz uses MATH12K for training and MATH-500 for evaluation.
MATH12K is the
12,000-problem training split of MATH~\citep{hendrycks2021math}
released with PRM800K~\citep{lightman2023lets}, with the remaining
500 problems held out for evaluation as MATH-500. We use the
\texttt{hiyouga/math12k} Hugging Face release, which provides the
problem statements and reference answers for these splits.\footnote{\url{https://huggingface.co/datasets/hiyouga/math12k}}
SVAMP-Quiz uses arithmetic word problems from SVAMP~\citep{patel2021svamp}
for cross-dataset evaluation only. Within each split, we group consecutive
problems into five-question quizzes. The quiz test sets contain 1,315
GSM8K questions, 500 MATH-500 questions, and 300 SVAMP questions; we retain their
individual-question mappings for paired analyses. Processed split counts
are in Appendix~\ref{app:quiz-data}.

Quiz prompts list five questions and request final answers as
``Question $i$: \texttt{\textbackslash boxed\{\ldots\}}''.
The maximum response length determines the shared response budget.
For analysis, we construct difficulty labels
from the base model's empirical solve rates on held-out questions; these labels
are never supplied in training or evaluation prompts.

\subsection{Correctness reward under a shared response budget}
\label{sec:reward}

For a quiz response $y$ with reference answers $g_1,\ldots,g_n$, let
$c_i(y,g_i)\in\{0,1\}$ denote the correctness score of the extracted
answer to question $i$. The task reward is
\begin{equation}
R(y,g_{1:n})=\sum_{i=1}^{n}c_i(y,g_i),
\qquad R\in\{0,\ldots,n\},
\end{equation}
with $n=5$ in most experiments. We extract answers as the last boxed answer under each question heading, and score them using
math-verify~\citep{mathverify}. Missing answers receive zero credit.
Single-question training uses a binary correctness reward. Details of
answer extraction, including how we score responses with missing headings
or unboxed answers, are in Appendix~\ref{app:quiz-scoring}.

The reward contains no explicit length penalty or supervision of the
reasoning trace. The shared response budget nevertheless creates \emph{implicit}
length pressure: tokens spent on one question leave fewer for later
answers and their potential correctness reward. The budget covers the
entire response, without fixed per-question allowances. Time pressure
here denotes a token constraint, not a wall-clock deadline.

\subsection{Training and evaluation}
\label{sec:training}

We use the suffix \textbf{Single} for policies trained on individual
questions and \textbf{Quiz} for policies trained on multi-question quizzes,
prefixed by the optimization algorithm (e.g., PPO-Single and PPO-Quiz).
These labels specify training format; evaluation format is stated separately.
Quiz policies train separately on GSM8K-Quiz and Math-Quiz; Single policies
train on the corresponding GSM8K and MATH12K source questions.
All start from the base model and use verl~\citep{sheng2024hybridflow}.
PPO~\citep{schulman2017ppo} uses an actor--critic with generalized
advantage estimation (GAE)~\citep{schulman2015gae}, and
GRPO~\citep{shao2024deepseekmath} uses group-relative advantages.
PPO samples one completion per prompt and GRPO eight.
GRPO includes Kullback--Leibler (KL) divergence relative to a reference
policy in its loss, with coefficient 0.04; PPO uses no explicit
reference-policy KL penalty. Within each question source and algorithm,
Single and Quiz share the starting checkpoint, advantage estimator, number
of completions per prompt, KL setting, training response cap, and
number of updates.

The training response cap (max response length) is 512 tokens for GSM8K-derived data and 1,024 for MATH12K-derived data, applied per question for Single and per quiz for Quiz; in the quiz setting, this cap is the shared response budget.
In the main PPO/GRPO comparisons, we train each method for 500 updates,
each processing 40 problems:
40 single-question prompts or eight five-question quizzes.
We report means and standard deviations, specifying the contributing
seeds with each result.
Appendix~\ref{app:training-configuration} summarizes these shared
settings and the evaluation configuration.

\paragraph{Evaluation protocol.}
We use greedy decoding with a response cap of 1,024 tokens for GSM8K-Quiz and SVAMP-Quiz and 2,048 for Math-Quiz; in quiz evaluation, this cap is the shared response budget. Single-question tests apply the same cap to each individual question (1,024 for GSM8K and SVAMP, 2,048 for MATH-500). Caps are identical across policies unless a budget sweep is specified.\footnote{The 4,096-token context
covers both prompt and response. GSM8K-Quiz and SVAMP-Quiz prompts leave
room for a 3,072-token response cap, whereas longer Math-Quiz prompts
require a lower cap to retain every input in full
(Appendix~\ref{app:training-configuration}).} These larger caps test whether
conciseness persists beyond the training budget; they can still cause
truncation. Quiz accuracy is per-question correctness, not the fraction
of fully correct quizzes. Mean length counts tokens per generated
response: one answer in single format or the whole quiz in quiz format.

\section{Experiments}
\label{sec:experiments}

The experiments address three questions: (1) Under shared response
budgets, how do quiz-trained policies compare in response length and
accuracy with single-question-trained policies, including those with
explicit length controls? (2) Can supervised adaptation to the quiz format
explain these results? (3) Does token use correlate with question
difficulty, measured by the base model's solve rate, after accounting for
question position? We also evaluate models on the original single-question
benchmarks and test robustness to response budgets, quiz sizes, and
starting models.

\subsection{Quiz response length and accuracy}
\label{sec:exp:quiz-performance}

We first evaluate on the held-out five-question quizzes in GSM8K-Quiz
and Math-Quiz, using policies trained on questions from the corresponding
GSM8K and MATH12K sources. The Math-Quiz evaluation questions come from
MATH-500 \citep{lightman2023lets}.
Table~\ref{tab:ppo-quiz-main} compares the base model,
single-trained and quiz-trained PPO and GRPO policies, and explicit length controls.
The length-penalty (LP) control LP-0.5 uses a coefficient of $\alpha=0.5$.
L1-exact and L1-max adapt the length-control rewards of
\citet{aggarwal2025l1} to PPO. Appendix~\ref{app:length-controls}
defines these objectives and reports the full LP sweep and
three-seed LP-0.3 comparison. Training and evaluation follow
Section~\ref{sec:training}.

\begin{table}[!hb]
\centering
\small
\setlength{\tabcolsep}{5pt}
\renewcommand{\arraystretch}{1.0}
\begin{tabular}{lrrrr}
\hline
Training data & \multicolumn{2}{c}{GSM8K / GSM8K-Quiz} & \multicolumn{2}{c}{MATH12K / Math-Quiz} \\
Quiz evaluation & \multicolumn{2}{c}{GSM8K-Quiz} & \multicolumn{2}{c}{Math-Quiz} \\
Method & Accuracy (\%) & Tokens & Accuracy (\%) & Tokens \\
\hline
Base model & $68.06$ & $924.1$ & $53.60$ & $1{,}403.6$ \\
PPO-Single & $70.54\pm2.27$ & $904.8\pm21.5$ & $54.13\pm2.44$ & $1{,}293.4\pm22.6$ \\
PPO-Quiz & $72.07\pm1.34$ & $\mathbf{458.5\pm19.4}$ & $59.27\pm1.60$ & $\mathbf{916.4\pm41.7}$ \\
PPO-Single + LP-0.5 & $68.31\pm4.87$ & $651.0\pm74.6$ & $55.00\pm0.53$ & $1{,}330.3\pm23.2$ \\
PPO-Single + L1-exact & $70.42\pm0.75$ & $918.4\pm18.1$ & $53.13\pm2.61$ & $1{,}343.3\pm48.5$ \\
PPO-Single + L1-max & $74.02\pm3.45$ & $682.7\pm83.4$ & $55.33\pm3.41$ & $1{,}299.3\pm26.5$ \\
GRPO-Single & $71.31\pm1.61$ & $931.0\pm20.1$ & $53.13\pm2.00$ & $1{,}324.2\pm22.9$ \\
GRPO-Quiz & $\mathbf{74.60\pm0.79}$ & $509.0\pm22.3$ & $\mathbf{64.00\pm0.20}$ & $1{,}121.3\pm21.1$ \\
\hline
\end{tabular}
\caption{In-distribution quiz evaluation. Quiz rows train on GSM8K-Quiz
or Math-Quiz; the other trained rows use individual questions from GSM8K
or MATH12K, respectively. Evaluation uses 1,315 questions with a 1,024-token
shared response budget on GSM8K-Quiz and 500 questions with a 2,048-token budget on
Math-Quiz. Accuracy is per question; tokens are per five-question quiz.
We report mean $\pm$ sample standard deviation across training seeds
42, 123, and 456 for all methods except the base model, which is evaluated once
(see Appendix~\ref{app:quiz-seeds} for per-seed results).
Bold marks the highest mean accuracy or lowest mean length.}
\label{tab:ppo-quiz-main}
\end{table}

\paragraph{Shorter responses while maintaining quiz accuracy.}
Under the shared response budgets in Table~\ref{tab:ppo-quiz-main},
PPO-Quiz reduces mean response length by approximately 49\% on
GSM8K-Quiz and 29\% on Math-Quiz relative to PPO-Single.
The corresponding mean accuracy differences are $+1.53$ and $+5.14$
percentage points. Both PPO and GRPO quiz-trained policies use fewer
tokens than the base model and their single-trained counterparts while
matching or exceeding their reported mean quiz accuracies. These
comparisons describe the reported means; the table also shows variation
across training seeds.

\paragraph{Comparison with explicit length controls.}
The LP reward reduces the credit for a correct answer in proportion
to its response length; incorrect answers receive zero reward.
Quiz training instead couples the questions through a shared response budget:
tokens spent on one question leave fewer for the others, creating
efficiency pressure through the correctness reward.
On GSM8K-Quiz, GRPO-Quiz uses 509.0 tokens compared with 651.0 for
LP-0.5, approximately 22\% fewer, with higher mean accuracy
(74.60\% versus 68.31\%). PPO-Quiz uses 458.5 tokens with 72.07\%
accuracy. Across-seed variation is reported in the table.

In the single-seed LP sweep, LP-0.3 reaches 76.4\% GSM8K-Quiz
accuracy with 827 tokens per quiz (Table~\ref{tab:lp-sweep}).
LP settings that match or
exceed PPO-Quiz's quiz accuracy use longer responses. The base model with a concise prompt
at the same 1,024-token shared response budget achieves 68.4\% accuracy with 932 tokens
per quiz (Appendix~\ref{app:length-controls}), compared with
PPO-Quiz's 72.1\% and 458 tokens.

\paragraph{Tighter budgets for single-question training.}
During training, PPO-Single can use the full response budget on one question,
while PPO-Quiz shares the same budget across five. It is therefore possible
that quiz training helps simply because each question gets fewer tokens on
average. To test this possibility, we train PPO-Single with one-fifth of the
quiz budget, which gives 102 tokens per question on GSM8K and 204 on MATH12K.
We keep the evaluation budgets unchanged and compare policies trained with
seed 42. On GSM8K-Quiz, the tighter budget makes little difference:
PPO-Single stays close to the base model, with 68.29\% accuracy and 921.9
tokens per quiz, while PPO-Quiz reaches 71.25\% with 437.0 tokens. On
Math-Quiz, PPO-Single learns to give shorter responses than PPO-Quiz (667.8
versus 949.1 tokens), but its accuracy drops to 38.60\%, compared with
59.40\% for PPO-Quiz. A smaller budget per question therefore does not by
itself explain the gains from quiz training.

\paragraph{Cross-dataset quiz evaluation.}
Under shared response budgets on other datasets, quiz-trained policies
also use fewer tokens than their single-trained counterparts
(Table~\ref{tab:cross-dataset}).
PPO-Quiz trained on GSM8K-Quiz uses 32\% fewer tokens on Math-Quiz
than PPO-Single trained on individual GSM8K questions, with mean
accuracy of 58.6\% versus 52.5\%. PPO-Quiz trained on Math-Quiz uses
31\% fewer tokens on GSM8K-Quiz than PPO-Single trained on individual
MATH12K questions, with mean accuracy of 76.2\% versus 69.5\%.
GRPO also uses fewer tokens without reducing mean quiz accuracy in
both directions. On SVAMP-Quiz, quiz-trained policies use 29--55\%
fewer tokens. PPO's mean accuracy remains similar, while GRPO's is
4.5 percentage points lower after training on GSM8K-Quiz and 2.50 points
higher after training on Math-Quiz. Appendix~\ref{app:cross-dataset}
gives the evaluation details.

\subsection{Single-question benchmark evaluation}
\label{sec:exp:single-question}

Here, each prompt supplies one benchmark question rather than a quiz.

\paragraph{Conciseness transfers to single-question inference.}
On the GSM8K single-question test, PPO-Quiz and GRPO-Quiz generate
27.9 and 29.7 fewer tokens per response than their single-trained
counterparts, respectively (95\% paired bootstrap confidence intervals
(CIs) for Quiz minus Single:
$[-32.0,-23.9]$ and $[-33.7,-26.0]$). Their observed accuracies remain close: 85.06\%
and 86.66\%, compared with 85.52\% and 85.44\% for PPO-Single and
GRPO-Single (Table~\ref{tab:single-transfer}). These results
show that shorter responses persist
when questions are presented individually, without a shared
response budget. In cross-dataset single-question evaluations,
quiz-trained policies reduce mean response length by approximately
5--9\% relative to their single-trained counterparts, with accuracy differences ranging
from $-1.7$ to $+2.0$ percentage points (Table~\ref{tab:ood-single-transfer}).
Appendix~\ref{app:single-transfer} describes the evaluation setup and
\hyperref[app:single-transfer-bootstrap]{paired bootstrap procedure}.

\begin{table}[!htbp]
\centering
\small
\setlength{\tabcolsep}{3pt}
\renewcommand{\arraystretch}{1.0}
\begin{tabular*}{\linewidth}{@{\extracolsep{\fill}}lrrrrrrrr@{}}
\hline
Training data & \multicolumn{4}{c}{GSM8K / GSM8K-Quiz} & \multicolumn{4}{c}{MATH12K / Math-Quiz} \\
Single-question test & \multicolumn{2}{c}{MATH-500} & \multicolumn{2}{c}{SVAMP} & \multicolumn{2}{c}{GSM8K} & \multicolumn{2}{c}{SVAMP} \\
Policy & Acc. (\%) & \shortstack{Mean\\tokens} & Acc. (\%) & \shortstack{Mean\\tokens} & Acc. (\%) & \shortstack{Mean\\tokens} & Acc. (\%) & \shortstack{Mean\\tokens} \\
\hline
Base model & 74.6 & 563 & 91.7 & 196 & 84.6 & 306 & 91.7 & 196 \\
PPO-Single & 73.6 & 566 & 92.7 & 191 & 85.3 & 300 & 91.3 & 195 \\
PPO-Quiz & 73.8 & 521 & 91.0 & 175 & 85.1 & 281 & 91.7 & 177 \\
GRPO-Single & 75.0 & 554 & 91.7 & 191 & 85.1 & 303 & 90.3 & 199 \\
GRPO-Quiz & 74.6 & 508 & 92.7 & 176 & 84.2 & 288 & 92.3 & 181 \\
\hline
\end{tabular*}

\caption{Cross-dataset evaluation on original single-question benchmarks.
Quiz rows train on GSM8K-Quiz or Math-Quiz; the other trained rows use
individual questions from GSM8K or MATH12K, respectively.
Trained policies use seed 42 and 500
training steps. The base model has no additional training. All use greedy decoding.
Accuracy is per question; tokens are the mean number of generated
response tokens. MATH-500 has 500 questions and a
2,048-token response cap. GSM8K (1,319 questions) and SVAMP (300
questions) use 1,024-token caps.}
\label{tab:ood-single-transfer}
\end{table}

\paragraph{Accuracy trade-offs on individual questions.}
The single-question trade-off differs across models. For DeepSeek-R1-Distill-Qwen-1.5B at a 1,024-token
response cap, PPO-Quiz has 75.0\% accuracy versus 78.3\% for LP-0.3
(Table~\ref{tab:deepseek-lengths}). Its first answer is shorter, but the
policy sometimes continues after answering the supplied question by
generating further questions and answers. This makes the full response
longer, so first-answer savings need not reduce total generation cost.

In the following sections, we investigate whether the improvements from quiz training arise simply from learning the multi-answer output format (Section~\ref{sec:exp:format-controls}) or from reallocating reasoning according to question difficulty (Section~\ref{sec:exp:allocation}).

\subsection{Supervised adaptation to the quiz format}
\label{sec:exp:format-controls}

It is possible that quiz training improves performance because it simply teaches the model to produce several numbered answers within one response.
To rule out this possibility, we compare with two supervised fine-tuning (SFT) controls
initialized from the same base model and trained on GSM8K-Quiz.
SFT-direct uses targets containing only five numbered final answers;
SFT-CoT uses chain-of-thought (CoT) targets built from
GSM8K's human-written reference solutions \citep{cobbe2021gsm8k},
followed by boxed answers. Quiz RL requires only final-answer correctness
and learns from its own sampled responses, without reference reasoning
traces. We train both SFT controls for three epochs to
approximately match PPO-Quiz's question exposure, giving 4,320 versus 4,000 quiz
presentations (Appendix~\ref{app:supervised-controls}). Both use a
learning rate of $10^{-5}$, batch size 32, and maximum sequence length
2,048, without an RL objective. Evaluation
uses the same 263 five-question GSM8K-Quiz test quizzes and 1,024-token
shared response budget as Table~\ref{tab:ppo-quiz-main}.

\begin{table}[!hb]
\centering
\small
\setlength{\tabcolsep}{7pt}
\renewcommand{\arraystretch}{1.0}
\begin{tabular}{lrrr}
\hline
Method & Accuracy (\%) & Tokens/quiz & At cap (\%) \\
\hline
SFT-direct & 26.01 & 51.7 & 0.0 \\
SFT-CoT & 64.94 & 496.5 & 3.8 \\
\hline
\end{tabular}
\caption{Supervised controls evaluated on GSM8K-Quiz. Accuracy is per
question; length is per quiz. ``At cap'' is the fraction of responses
with recorded length at least 1,024 tokens.}
\label{tab:sft-controls}
\end{table}

SFT-direct produces very short responses but reaches only 26.01\%
accuracy. Adding reasoning supervision raises accuracy to 64.94\%,
with a mean length of 496.5 tokens (Table~\ref{tab:sft-controls}).
Under the same shared response budget, PPO-Quiz achieves 72.07\% mean
quiz accuracy with 458.5 tokens: 7.12
percentage points higher accuracy and approximately 8\% fewer tokens
than SFT-CoT. These supervised controls therefore do not reproduce
PPO-Quiz's accuracy--length trade-off. This comparison does not isolate
a causal effect of token allocation: the training objectives and
supervision differ, and SFT-CoT still reaches the cap on some quizzes.
We next test difficulty sensitivity directly through controlled
question arrangements.

\begin{figure}[t]
\centering
\includegraphics[width=\linewidth]{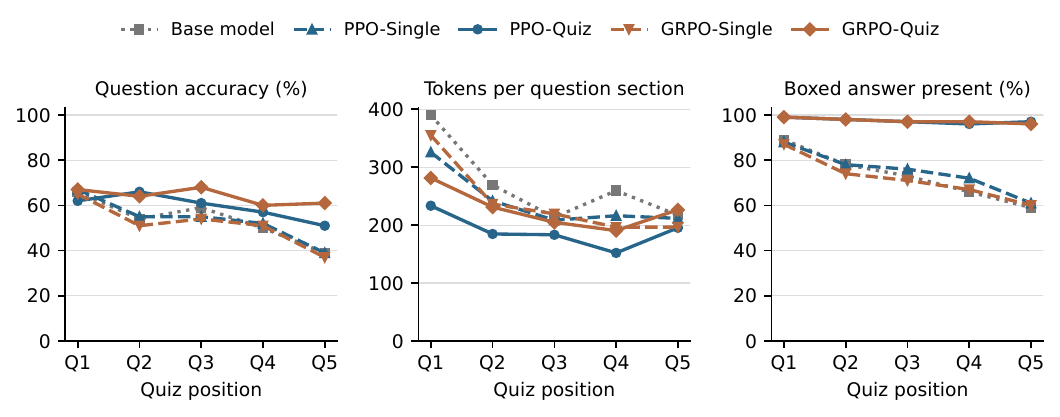}
\caption{Math-Quiz evaluation by question position. The base model and
policies trained on questions from MATH12K use greedy decoding on the
same 100 five-question quizzes with a shared response budget of 2,048 tokens.
Token means include all
quizzes, with zero for undetected question sections.
Appendix~\ref{app:position-diagnostics} gives the measurement details.}
\label{fig:position-diagnostics}
\end{figure}

\subsection{Difficulty-sensitive allocation}
\label{sec:exp:allocation}

We account for where a question appears in the quiz because tokens
spent on earlier answers leave fewer for later ones.

\paragraph{Performance across quiz positions.}
Under the shared response budget for Math-Quiz, quiz-trained policies use
shorter responses while maintaining overall quiz accuracy relative to
their single-trained counterparts
(Figure~\ref{fig:position-diagnostics}). Their largest accuracy gains
occur on the fifth question (Q5): 12 and 24 percentage points for PPO
and GRPO, respectively. GSM8K-Quiz also shows higher overall accuracy
and better late-question answer coverage, while single-trained policies score higher at some
early positions (Appendix~\ref{app:position-diagnostics}). We see the same
pattern against the base model, where PPO-Quiz answers 98 more questions
correctly at Q4--Q5 but 56 fewer at Q1--Q3 (Table~\ref{tab:position-rates}).
However, better accuracy on later questions does not always come at the cost
of earlier ones. When we evaluate on ten-question quizzes, the policy trained
on two-question quizzes has higher average accuracy than the base model at
Q1--Q4 (73.1\% versus 70.6\%) as well as at Q5--Q9 (48.7\% versus 14.4\%;
Table~\ref{tab:ten-question-positions}). We next use
controlled question arrangements to test difficulty sensitivity.

We analyze the PPO-Quiz policy trained on each quiz dataset using
controlled evaluation quizzes. These variants of GSM8K-Quiz and Math-Quiz
regroup held-out source questions from GSM8K and MATH-500 to control
difficulty composition and ordering. A question's difficulty is defined by the base model's empirical
solve rate $p$ over eight stochastic single-question samples: easy
questions have $p\geq 0.75$ and hard questions have $p\leq 0.25$.
Questions between these thresholds are medium difficulty.
These labels are used only to construct these evaluation quizzes and are
never provided during training or in the evaluation prompt. Shared response
budgets remain 1,024 tokens for GSM8K-Quiz variants and 2,048 for Math-Quiz
variants.

\paragraph{Controlling for position.}
On randomized easy/hard packs, we regress per-question response length
on hardness $h=1-p$ with question-position fixed effects
(Appendix~\ref{app:allocation-details}). PPO-Quiz has positive hardness
slopes on both datasets, with 95\% quiz-clustered confidence intervals
excluding zero (Table~\ref{tab:allocation-slopes}), so it uses more
tokens for harder questions even after accounting for their position.
The slopes remain positive when difficulty is measured with PPO-Quiz's own
solve rate (Appendix~\ref{app:allocation-details}).

\begin{wrapfigure}{r}{0.42\linewidth}
\vspace{-0.9\baselineskip}
\centering
\includegraphics[width=\linewidth]{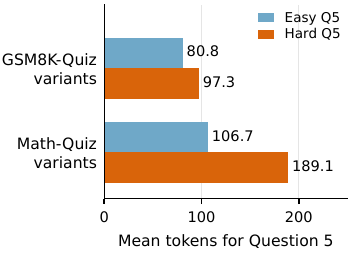}
\caption{PPO-Quiz mean Q5 tokens in paired quizzes with medium-difficulty
Q1--Q4 fixed and an easy or hard Q5 (22 GSM8K-Quiz and 14 Math-Quiz
pairs). Each policy is evaluated on variants of its own training quiz
dataset; a missing Q5 heading counts as zero tokens.}
\label{fig:allocation-controls}
\vspace{-0.8\baselineskip}
\end{wrapfigure}
\paragraph{Changing difficulty at a fixed position.}
We compare pairs of quizzes with the same four medium-difficulty
questions in positions 1--4 and an easy or a hard question at position 5.
We do not reuse questions across pairs. The available
91 GSM8K and 59 MATH-500 medium questions therefore yield 22 and 14
pairs, respectively
(\hyperref[app:fixed-q5-construction]{Appendix~\ref{app:allocation-details}}).
For GSM8K-Quiz variants,
PPO-Quiz uses an average of 80.8 tokens for the easy final question and
97.3 for the hard one. For Math-Quiz variants, the corresponding
averages are 106.7 and 189.1 tokens (Figure~\ref{fig:allocation-controls}).
We identify the Q5 section by its heading and assign zero tokens when
the heading is missing, so every quiz contributes to the average.
The Q5 heading is detected in 21 of 22 GSM8K-Quiz responses and
13 of 14 Math-Quiz responses in each condition.
The longer responses to hard final questions support difficulty-sensitive
allocation with the preceding questions and final position held fixed.
The easy and hard versions use different final questions, so the
comparison reflects differences in content as well as difficulty.

\paragraph{Alternating difficulty across positions.}
Hard questions also receive more tokens in both easy--hard--easy--hard--easy
and hard--easy--hard--easy--hard packs on both datasets.
Appendix~\ref{app:allocation-details} reports these results alongside
all-easy/all-hard quizzes.
Table~\ref{tab:math500-difficulty-budget} in
Appendix~\ref{app:allocation-details} also compares response lengths across
Math-Quiz difficulty levels at shared response budgets of 512 and 1,024 tokens.

\paragraph{Average length across positions.}
After shuffling question order, PPO-Quiz shows smaller differences in
average response length across Q1--Q5 than the base model
(Table~\ref{tab:additional-allocation}). The separate difficulty tests
show that PPO-Quiz still uses more tokens for harder questions.

\paragraph{Changing which questions appear together.}
We also test whether the other questions in a quiz affect accuracy. We take
ten questions, five with short responses from the base model and five with
long responses, and arrange them into two quizzes in two ways. In the
separate setting, one quiz contains the five short questions and the other
contains the five long ones. In the mixed setting, we swap two questions
between the quizzes without changing their positions, so each quiz contains
both types. This way, each question stays at the same position and only the
questions around it change. We use shared response budgets of 512 tokens for
GSM8K and 1,024 for MATH-500, so that the questions compete more for tokens.
Table~\ref{tab:regrouping} shows that mixing has little effect on PPO-Quiz,
while accuracy drops more for the base model and PPO-Single, especially on
MATH-500. Appendix~\ref{app:regrouping} gives the details.

\begin{table}[!htbp]
\centering
\small
\setlength{\tabcolsep}{7pt}
\renewcommand{\arraystretch}{1.0}
\begin{tabular}{llrrr}
\hline
Dataset & Policy & Separate (\%) & Mixed (\%) & Change (pp) \\
\hline
GSM8K & Base model & 36.76 & 34.51 & $-2.25$ \\
 & PPO-Single & 37.50 & 35.88 & $-1.62$ \\
 & PPO-Quiz & 68.74 & 69.19 & $+0.45$ \\
\hline
MATH-500 & Base model & 45.96 & 33.76 & $-12.20$ \\
 & PPO-Single & 44.85 & 32.11 & $-12.75$ \\
 & PPO-Quiz & 57.99 & 56.52 & $-1.47$ \\
\hline
\end{tabular}
\caption{Accuracy when short and long questions are kept in separate quizzes
or mixed. Results for trained policies are averaged over training seeds 42,
123, and 456.}
\label{tab:regrouping}
\end{table}

Together, these controlled evaluations support
difficulty-sensitive allocation beyond a fixed position-only pattern.

\subsection{Additional models}
\label{sec:exp:additional-models}

Under shared response budgets on GSM8K-Quiz, PPO-Quiz reduces mean
quiz response length by more than half on DeepSeek-R1-Distill-Qwen-1.5B
and Llama-3.2-3B-Instruct relative to their base models, with similar
or higher observed quiz accuracy (Table~\ref{tab:additional-models}).
Appendix~\ref{app:deepseek-distributions} reports single-question
results for both models and examines how changing the response cap
affects DeepSeek's results.

\subsection{Robustness to training and evaluation settings}
\label{sec:exp:robustness}

\paragraph{Varying the shared response budget.}
We evaluate PPO-Single, PPO-Quiz, and LP-0.3 on GSM8K-Quiz
with shared response budgets of 256, 512, 1,024, and 2,048 tokens, keeping
each policy's checkpoint fixed across budgets
(Figure~\ref{fig:budget-sweep}).
At a shared response budget of 512 tokens, PPO-Quiz reaches 69.66\% quiz accuracy,
compared with 36.43\%
for PPO-Single and 44.26\% for LP-0.3. From 512 to 2,048 tokens,
PPO-Quiz maintains about 70--71\% accuracy while using 423--446 tokens
per quiz. At 1,024 and 2,048 tokens, LP-0.3 achieves higher accuracy
than PPO-Quiz but uses more tokens.
Appendix~\ref{app:budget-sweep} reports the full results.

\paragraph{Varying quiz size.}
We train PPO-Quiz on variants of GSM8K-Quiz containing two, three, or
five questions per quiz and test it on variants with two, three, five,
or ten questions per quiz. With a
shared response budget of 1,024 tokens, the model trained on
three-question quizzes achieves 53.39\% accuracy on ten-question
quizzes, compared with 32.06\% for PPO-Single. This shows that
PPO-Quiz can handle longer quizzes than those seen during training.
We also test a shared response budget that grows with the number of questions,
keeping the average token allowance per question roughly the same.
Appendix~\ref{app:quiz-size} reports results for both settings.

\section{Discussion and Limitations}
\label{sec:discussion}

Our goal is efficient reasoning. We ask whether a model can answer more
questions correctly within the same response budget or maintain its
accuracy while using fewer tokens.
Under a shared response budget, spending more tokens on one question
leaves fewer for the others. The correctness reward therefore encourages
efficient use of the available tokens. Our results support this training environment as a
way to reduce token use while retaining similar accuracy in many
comparisons. The resulting responses also remain sensitive to difficulty.
Experiments controlling question position show that quiz-trained PPO
policies use more tokens on harder questions, although
they do not isolate how much of the quiz performance under a shared
response budget is caused by changes in allocation. The comparison with explicit length controls shows that
the resulting accuracy--length trade-off depends on the evaluation
budget and task.

\paragraph{Model scale.}
Our experiments cover Qwen2.5-Math-1.5B-Instruct,
DeepSeek-R1-Distill-Qwen-1.5B, and Llama-3.2-3B-Instruct, extending
the evaluation across model variants up to 3B parameters. Results for
DeepSeek and Llama are reported in Appendix~\ref{app:additional-models}
(quiz evaluation) and Appendix~\ref{app:deepseek-distributions}
(single-question evaluation). We have not evaluated 8B, 16B, 32B, or larger models. Whether training with a shared response budget yields
similar benefits as model capacity increases remains an open question.

\paragraph{Task scope.}
The experiments focus on mathematical reasoning with automatically
verifiable final answers. Applying the approach to code generation,
planning, or open-ended tasks would require suitable correctness
signals and a choice of which tasks should use a shared response budget. Transfer
to these domains remains untested.

\paragraph{Measuring efficiency.}
We measure inference efficiency using response-token counts.
We have not directly measured inference runtime or energy use.

\paragraph{Mixed quiz sizes.}
In our experiments, each policy is trained on quizzes of a single size. It
would be interesting to train one policy on a mix of sizes, for example one,
five, and ten questions per prompt, and see whether this improves both
accuracy and token use across quiz sizes.

\section{Conclusion}
\label{sec:conclusion}
We asked whether a shared response budget could encourage efficient,
difficulty-sensitive reasoning without explicitly rewarding shorter
responses. We introduced quiz-format RL, where five questions share one
prompt and one response budget, and the reward is the number of correct
answers. Tokens spent on one question are unavailable for the others.
This creates implicit time pressure: no length penalty, no difficulty labels,
and no per-question target lengths. In our main Qwen experiments,
quiz-trained policies use fewer tokens and achieve higher mean quiz
accuracy than the base and single-question-trained models under the same
evaluation budgets. Token savings also extend to single-question and
cross-dataset evaluation. In controlled quizzes, PPO-Quiz uses more tokens
for questions the base model finds harder, even after accounting for
question position. Our supervised controls do not reproduce PPO-Quiz's
accuracy--length trade-off. A tighter budget per question during
single-question training does not reproduce these gains, and quiz-trained
policies are more robust when questions that need short and long responses
are mixed. Correctness-driven training under a shared
budget can thus produce shorter responses that remain sensitive to
difficulty, without specifying a length for each answer. Here the pressure
shapes only how much reasoning each math question receives. As a next step,
we plan to investigate how time pressure in more complex agent environments
can lead to different reasoning strategies.

\label{page:main-text-end}

\subsection*{AI use statement}
During the preparation of this manuscript, the authors used AI tools solely for grammar correction, language editing, and proofreading. The authors reviewed and verified all AI-assisted edits and take full responsibility for the final manuscript.

\bibliographystyle{iclr2027_conference}
\bibliography{references}

\clearpage
\appendix
\raggedbottom
\makeatletter
\setlength{\@fptop}{0pt}
\setlength{\@fpsep}{12pt}
\setlength{\@fpbot}{0pt plus 1fil}
\makeatother
\setcounter{table}{0}
\renewcommand{\thetable}{\Alph{section}.\arabic{table}}
\renewcommand{\theHtable}{appendix.\thetable}
\section{Dataset and implementation details}
\label{app:method-details}

\subsection{Dataset splits and quiz construction}
\label{app:quiz-data}

GSM8K contains grade-school math word problems \citep{cobbe2021gsm8k}.
MATH12K and MATH-500 use competition mathematics problems from
MATH \citep{hendrycks2021math}; MATH-500 is the 500-problem held-out
subset used by \citet{lightman2023lets}. Their split combines the
7,500 original MATH training problems with 4,500 original test problems,
reserving the remaining 500 for evaluation. The released training split
contains 12,000 problems; our processed training data contain 11,998
before quiz grouping (Table~\ref{tab:quiz-splits}).
For cross-dataset evaluation,
we also use SVAMP, which tests variations of arithmetic word problems
\citep{patel2021svamp}. We construct SVAMP-Quiz from 300 SVAMP
questions, grouped into 60 five-question quizzes, for evaluation only.

Table~\ref{tab:quiz-splits} gives the source splits and sizes of
GSM8K-Quiz, Math-Quiz, and SVAMP-Quiz. Within each source split,
consecutive groups of five questions form
quizzes; incomplete final groups are dropped. We retain the mapping
from each quiz item to its original question for paired analyses.
The GSM8K single-question test set contains 1,319 questions, of which
1,315 appear in the GSM8K-Quiz test split. All 500 MATH-500 questions
appear in the Math-Quiz test split and in single-question evaluation.
For each training question source, Single policies train on individual
questions and Quiz policies on the corresponding quiz dataset.
Each policy is initialized separately from the base model.

\begin{table}[!htbp]
\centering
\small
\setlength{\tabcolsep}{4pt}
\renewcommand{\arraystretch}{1.15}
\begin{tabular}{lllrrr}
\hline
Quiz dataset & Source & Split & Questions & Quizzes & Used questions \\
\hline
GSM8K-Quiz & GSM8K & Train & 7,473 & 1,494 & 7,470 \\
           & GSM8K & Test & 1,319 & 263 & 1,315 \\
Math-Quiz & MATH12K & Train & 11,998 & 2,399 & 11,995 \\
          & MATH-500 & Test & 500 & 100 & 500 \\
SVAMP-Quiz & SVAMP & Test & 300 & 60 & 300 \\
\hline
\end{tabular}
\caption{Quiz datasets and their source splits. Each quiz contains five
questions; used questions exclude incomplete final groups. SVAMP-Quiz
is used only for evaluation.}
\label{tab:quiz-splits}
\end{table}

\subsection{Answer extraction and scoring}
\label{app:quiz-scoring}

For quiz responses, we identify ``Question $i$'', ``Q$i$'', or ``Q.$i$''
headings in question order and score the text between them using math-verify. We first
check the last boxed answer, with a numeric fallback for plain-number
references, and check unboxed text when no complete boxed answer is
available. Missing headings do not invalidate earlier answers. When
the text between two detected headings covers several questions, we
assign boxed answers in question order if their count matches the number
of questions. Otherwise, we score only the question named by the first
heading, using the text up to its first box if one is present; the final
segment uses its last boxed answer. If no headings are found, we match
answers by position only when the response contains exactly $n$ boxes.
Answers that cannot be assigned to a question or verified receive no credit.

For Qwen cross-dataset single-question evaluation, accuracy is per
question and response length counts generated tokens, including reasoning,
answers, and formatting. The response cap applies to the entire response.
Appendix~\ref{app:deepseek-distributions} defines the separate first-answer
and full-generation length measures used for DeepSeek.

\subsection{Training and evaluation configuration}
\label{app:training-configuration}

Table~\ref{tab:training-configuration} collects the main training settings
for Single and Quiz within each algorithm. We initialize a
separate policy for each training question source, algorithm, and format.
The training cap applies to one
question in Single and defines the shared response budget for the entire
five-question response in Quiz.
There are no fixed per-question allowances within a quiz.
Evaluation caps and contributing seeds are specified with each result,
including the budget and quiz-size
sweeps. Both algorithms use AdamW with weight decay 0.01 and constant
learning rates, without warm-up.
The training backend uses fully sharded data parallelism (FSDP);
PPO uses generalized advantage estimation (GAE).

\paragraph{Context-length constraint.}
The tokenized prompt and generated response must together fit within
the model's 4,096-token context. Including instructions, chat formatting
and the assistant prefix, the longest five-question test prompts are
606 tokens on GSM8K-Quiz, 375 on SVAMP-Quiz and 1,159 on Math-Quiz. Thus, a
3,072-token response cap fits every GSM8K-Quiz and SVAMP-Quiz test quiz, but
exceeds the available context for two Math-Quiz prompts
longer than 1,024 tokens. The 2,048-token Math-Quiz response cap
accommodates all test prompts without input truncation. These lengths
describe context feasibility; the response caps used for each experiment
are reported with its results.

\begin{table}[!htbp]
\centering
\small
\setlength{\tabcolsep}{6pt}
\renewcommand{\arraystretch}{1.15}
\begin{tabular}{lcc}
\hline
Setting & PPO & GRPO \\
\hline
Initial model & \multicolumn{2}{c}{Qwen2.5-Math-1.5B-Instruct} \\
Training framework & \multicolumn{2}{c}{verl v0.7.0} \\
Training backend & \multicolumn{2}{c}{FSDP} \\
Training question sources & \multicolumn{2}{c}{GSM8K and MATH12K, trained separately} \\
Advantage estimation & GAE (actor--critic) & Group-relative \\
Actor learning rate & $10^{-6}$ & $10^{-6}$ \\
Critic learning rate & $10^{-5}$ & --- \\
Training sampling temperature & 1.0 & 1.0 \\
Completions per prompt & 1 & 8 \\
Prompt batch (Single / Quiz) & 40 / 8 & 40 / 8 \\
Minibatch, in prompts (Single / Quiz) & 20 / 4 & 20 / 4 \\
Reference-policy KL & No explicit penalty & In policy loss, coefficient 0.04 \\
Training updates & 500 & 500 \\
Questions per Single / Quiz prompt & 1 / 5 & 1 / 5 \\
Training cap: GSM8K source & 512 & 512 \\
Training cap: MATH12K source & 1,024 & 1,024 \\
\hline
Main evaluation decoding & Greedy & Greedy \\
Evaluation cap: GSM8K source & 1,024 & 1,024 \\
Evaluation cap: MATH-500 source & 2,048 & 2,048 \\
\hline
\end{tabular}
\caption{Main training and evaluation settings for Single and Quiz policies.
Batch sizes count prompts before completion sampling.
Source labels apply to both individual questions and their quiz datasets.
Caps are in tokens per generated response.
Budget and quiz-size sweeps specify their changes separately.}
\label{tab:training-configuration}
\end{table}

\paragraph{Prompt template.}
Single and Quiz use the same instruction block in a user message,
followed by one or five numbered question blocks. The model's chat
template is applied before generation. The shared message structure is:
\begin{center}
\begingroup
\setlength{\fboxsep}{8pt}
\fcolorbox{black!20}{black!3}{%
\begin{minipage}{\dimexpr\linewidth-2\fboxsep-2\fboxrule\relax}
\small\ttfamily\raggedright
Please solve each question step by step using mathematical reasoning
and equations; LaTeX notation is allowed.\par
Do not write or rely on Python, SymPy, code, or pseudocode.\par
Answer every question without exception, in order, label each response
with its question number, and put each final answer within
\textbackslash{}boxed\{\}.
\par\medskip
Question 1:\\
\textit{[question text]}
\par\smallskip
\ldots
\par\smallskip
Question $n$:\\
\textit{[question text]}
\end{minipage}}
\endgroup
\end{center}
The template contains $n$ question blocks, separated by blank lines;
the bracketed text and ellipsis above are placeholders. LP uses this same
template. L1 training inserts ``Think for $b$ tokens.'' as the final
line of the instruction block, before the questions, with $b$ defined
in Appendix~\ref{app:length-controls}.

\subsection{Supervised format controls}
\label{app:supervised-controls}
SFT-direct and SFT-CoT use the same seed-42 split of 1,494 GSM8K-Quiz
training examples, with 30 reserved for validation and 1,464 for training.
Each epoch uses 45 batches of 32 quizzes, with the final partial batch
dropped. Training for three epochs gives 135 updates and
$3\times45\times32=4{,}320$ quiz presentations, compared with
$500\times8=4{,}000$ for PPO-Quiz. Since each quiz contains five
questions, these correspond to 21,600 and 20,000 question presentations,
respectively. The methods therefore see similar numbers of problems,
although their update counts and training costs differ.

For SFT-CoT, we combine the human-written reference solutions under
numbered question headings, remove calculator annotations, and box
each final answer. We use all reference solutions without filtering
by length. Quiz RL learns from its own generated responses, using
only final-answer correctness for the reward.

\section{Details of the allocation probes}
\label{app:allocation-details}
\setcounter{table}{0}

\paragraph{Difficulty labels.}
We sample eight single-question responses from the base model
(Qwen2.5-Math-1.5B-Instruct) for each held-out question, using
temperature 0.8, top-$p=1$, and no top-$k$ restriction. Response caps
are 1,024 tokens for GSM8K and 2,048 for MATH-500. Each sample is
scored with the single-question answer verifier; the empirical solve
rate is $p=(\text{correct samples})/8$. We label questions easy when
$p\geq0.75$, hard when $p\leq0.25$, and medium otherwise. These
labels are fixed across policies and used only to construct the
analysis sets; they are absent from training and evaluation prompts.
The allocation probes below are controlled variants of GSM8K-Quiz and
Math-Quiz, regrouped or reordered from held-out GSM8K and MATH-500
source questions. The PPO-Quiz policies use training seed 42.

\paragraph{Measurement.}
We segment responses using the detected ``Question $i$'' or ``Q$i$''
headings. Each span extends from its heading to the next detected
heading or the end of the response, and is tokenized separately with
the model tokenizer. The preamble before the first heading is kept
separate. Consequently, per-question length includes headings, reasoning,
and final-answer text, and separate tokenization can introduce boundary
differences from whole-response token counts. A missing heading receives
zero tokens in descriptive averages and is excluded from the regression.
Heading detection indicates an identifiable span, not a complete or
correct answer. Missing intermediate headings can also make a detected
span cover text intended for more than one question.

\paragraph{Randomized packs and regression.}
The randomized pack builder shuffles the easy and hard pools and chooses
between them at each position until one pool is exhausted, after which
it draws from the remaining pool. It uses each selected question once
and drops the incomplete final quiz. This yields 245 GSM8K-Quiz and 88
Math-Quiz probe examples; it does not guarantee balanced difficulty at each
position. For each policy and dataset, the fitted model is
\begin{equation}
L_{qi}=\alpha+\beta(1-p_{qi})+
\sum_{j=2}^{5}\gamma_j\mathbf{1}[i=j]+\epsilon_{qi},
\end{equation}
where $L_{qi}$ is the token count of a detected segment at position $i$
in quiz $q$, and $p_{qi}$ is the base model's solve rate for that question. We fit
the model by ordinary least squares on segments with detected headings.
The slope $\beta$ measures tokens per unit increase in hardness,
rather than a binary hard--easy group difference.

\paragraph{Confidence intervals.}
Questions within a quiz have a shared response budget, so their
measurements need not be independent. We cluster standard errors by
quiz and report normal-approximation 95\% intervals,
$\hat\beta\pm1.96\,\mathrm{SE}_{\mathrm{quiz}}(\hat\beta)$.
These intervals describe uncertainty across evaluation quizzes with
each evaluated model held fixed. Different rates of missing headings mean
that the policies' fitted samples differ; the slopes are not a paired
estimate of the effect of training.

\paragraph{Position-controlled slopes.}
Table~\ref{tab:allocation-slopes} reports the fitted slopes and segment
counts. PPO-Quiz has positive hardness slopes on both quiz variants, with
95\% quiz-clustered confidence intervals excluding zero. It therefore uses
more tokens for harder questions even after accounting for their position,
showing difficulty-sensitive allocation in its shorter responses
(Section~\ref{sec:exp:allocation}). The base model also has positive
slopes; its responses are longer, and its fitted sample differs, so the
two rows describe each policy separately.

\begin{table}[!htbp]
\centering
\small
\setlength{\tabcolsep}{6pt}
\renewcommand{\arraystretch}{1.15}
\begin{tabular}{llrrl}
\hline
Quiz variant & Policy & Segments & Hardness slope & 95\% CI \\
\hline
GSM8K-Quiz & Base model & 1,146 & 51.51 & $[24.63,\ 78.39]$ \\
      & PPO-Quiz & 1,208 & 34.75 & $[7.52,\ 61.99]$ \\
Math-Quiz & Base model & 362 & 255.05 & $[148.50,\ 361.59]$ \\
        & PPO-Quiz & 439 & 75.89 & $[27.89,\ 123.89]$ \\
\hline
\end{tabular}
\caption{Position-controlled allocation on randomized easy/hard quiz variants.
Slopes are tokens per unit increase in $1-p$, where $p$ is the base model's solve
rate. Intervals quantify uncertainty across evaluation quizzes with
each evaluated model held fixed, not variation across training seeds.
Missing headings are excluded from the regression; segment counts
therefore differ across policies. Measurement, pack construction and
interval estimation are detailed in Appendix~\ref{app:allocation-details}.}
\label{tab:allocation-slopes}
\end{table}

\paragraph{Difficulty measured by PPO-Quiz.}
The slopes in Table~\ref{tab:allocation-slopes} measure difficulty using the
base model's solve rate. After training, PPO-Quiz may find a different set of
questions hard. We therefore repeat the PPO-Quiz regression using its own
solve rate, estimated from eight responses per question with the sampling
settings described above. The quiz responses and their token counts are
unchanged. The slopes remain positive, with 34.76 on GSM8K-Quiz (95\% CI
$[9.48, 60.03]$) and 73.73 on Math-Quiz ($[28.71, 118.75]$). So PPO-Quiz
also uses more tokens on the questions that it finds harder.

\paragraph{Paired quizzes at a fixed position.}
\label{app:fixed-q5-construction}
We shuffle the medium, easy, and hard question pools, then divide the
medium questions into groups of four. Each group forms Q1--Q4 of two
quizzes in the same order. One quiz ends with an easy Q5 and the other
with a hard Q5. No question is reused across different pairs.
There are 91 medium questions in GSM8K and 59 in MATH-500, giving
$\lfloor 91/4\rfloor=22$ and $\lfloor 59/4\rfloor=14$ pairs, respectively.
Both datasets have enough easy and hard questions for these pairs.
Three medium questions remain unused in each dataset. Each pair
contributes two quiz responses, giving 44 GSM8K-Quiz and 28 Math-Quiz
probe responses in total for Figure~\ref{fig:allocation-controls}.

\paragraph{Alternating packs.}
Table~\ref{tab:alternating-allocation} reports descriptive means for
the two alternating arrangements. Each arrangement is constructed
from the held-out easy and hard pools. The two arrangements need not
contain the same questions, so they are complementary probes rather
than a paired reversal of identical quizzes. For each dataset, results
use one PPO-Quiz checkpoint trained with seed 42 and the shared response budget
used in the main evaluation.

\begin{table}[!htbp]
\centering
\small
\setlength{\tabcolsep}{7pt}
\renewcommand{\arraystretch}{1.15}
\begin{tabular}{llrrr}
\hline
Quiz variant & Order & Quizzes & Easy tokens & Hard tokens \\
\hline
GSM8K-Quiz & EHEHE & 68 & 84.0 & 103.3 \\
      & HEHEH & 45 & 83.7 & 113.2 \\
Math-Quiz & EHEHE & 48 & 157.4 & 248.9 \\
        & HEHEH & 32 & 134.9 & 247.2 \\
\hline
\end{tabular}
\caption{Mean tokens per question in alternating easy (E) and hard (H)
quiz variants, including zero tokens for missing headings. Hard questions
receive more tokens under both arrangements on both datasets.}
\label{tab:alternating-allocation}
\end{table}

\paragraph{Homogeneous packs and shuffled order.}
PPO-Quiz uses more tokens per question in all-hard quizzes than in
all-easy quizzes on both datasets (Table~\ref{tab:additional-allocation}).
We also evaluate each quiz in four shuffled question orders, generated
using seed 42. This gives $263\times4=1{,}052$ GSM8K-Quiz responses and
$100\times4=400$ Math-Quiz responses per policy. For each policy, we
calculate the mean token count at each position (Q1--Q5) across these
responses, then report the difference between the largest and smallest
of these five means. If a question heading is missing, we record zero
tokens for that position. PPO-Quiz has a smaller difference than the base model
on both datasets (Table~\ref{tab:additional-allocation}).

\begin{table}[!htbp]
\centering
\small
\setlength{\tabcolsep}{6pt}
\renewcommand{\arraystretch}{1.15}
\begin{tabular}{lrrrr}
\hline
 & \multicolumn{2}{c}{PPO-Quiz: tokens/question}
 & \multicolumn{2}{c}{Difference across positions (tokens)} \\
Quiz variant & All-easy & All-hard & Base model & PPO-Quiz \\
\hline
GSM8K-Quiz & 87.3 & 103.4 & 110.5 & 11.7 \\
Math-Quiz & 173.3 & 197.5 & 173.2 & 56.0 \\
\hline
\end{tabular}
\caption{Two complementary controls on quiz variants. Left: mean tokens per
question in quizzes containing only easy or only hard questions.
Right: we average token counts separately for Q1--Q5 across all shuffled
quizzes and report the largest of these five averages minus the smallest.
Smaller values indicate more similar average answer lengths across
positions.}
\label{tab:additional-allocation}
\end{table}

\paragraph{Separate and mixed quizzes.}
\label{app:regrouping}
We rank the questions in each dataset by the length of the base model's
single-question response. We call the lower half short questions and the
upper half long questions. These names refer to the length of the response,
not the length of the question. We then form groups of ten, with five short
and five long questions in each group. This gives 131 groups for GSM8K and
50 for MATH-500, and the five GSM8K questions that are left over form one
extra quiz that is the same in both settings. We arrange every group into
two quizzes in two ways. In the separate setting, one quiz contains the five
short questions and the other contains the five long ones. In the mixed
setting, we swap the last two questions between the two quizzes. One quiz
then has three short and two long questions, and the other has three long
and two short. A question that moves to the other quiz keeps its position,
so only the questions around it change. We repeat this with five rotations
of the question order, so that every question appears once at each position.
The shared response budget is 512 tokens per quiz for GSM8K and 1,024 for
MATH-500.

Table~\ref{tab:regrouping-details} reports the results. When the questions
are mixed, all three policies spend a larger share of their tokens on the
long questions, which leaves fewer tokens for the short ones. PPO-Quiz loses
less accuracy on the short questions than the base model and PPO-Single, and
its overall accuracy also changes less. We also ran this comparison with
larger budgets of 1,024 and 2,048 tokens, where the questions compete less for
tokens and mixing changes accuracy much less for all three policies.

\begin{table}[!htbp]
\centering
\small
\setlength{\tabcolsep}{4pt}
\renewcommand{\arraystretch}{1.15}
\begin{tabular}{llrrrr}
\hline
 & & Tokens on long & \multicolumn{3}{c}{Accuracy change (pp)} \\
Dataset & Policy & questions (\%) & All [95\% CI] & Long & Short \\
\hline
GSM8K & Base model & $49.75\rightarrow58.62$ & $-2.25$ $[-3.21,-1.28]$ & $+3.45$ & $-7.97$ \\
 & PPO-Single & $49.36\rightarrow57.92$ & $-1.62$ $[-2.33,-0.90]$ & $+3.68$ & $-6.93$ \\
 & PPO-Quiz & $55.25\rightarrow58.91$ & $+0.45$ $[-0.33,+1.23]$ & $+5.93$ & $-5.03$ \\
\hline
MATH-500 & Base model & $43.70\rightarrow67.50$ & $-12.20$ $[-14.24,-10.16]$ & $+8.56$ & $-32.96$ \\
 & PPO-Single & $40.65\rightarrow66.72$ & $-12.75$ $[-14.84,-10.59]$ & $+9.68$ & $-35.17$ \\
 & PPO-Quiz & $56.10\rightarrow65.06$ & $-1.47$ $[-2.63,-0.32]$ & $+5.36$ & $-8.29$ \\
\hline
\end{tabular}
\caption{Accuracy and token use on separate and mixed quizzes, with shared
response budgets of 512 tokens for GSM8K and 1,024 for MATH-500. Accuracy
changes are mixed minus separate. The token percentages are shown as
separate $\rightarrow$ mixed. Confidence intervals are paired bootstrap
intervals over the groups of ten questions.}
\label{tab:regrouping-details}
\end{table}

\paragraph{Response length by quiz difficulty.}
We group the 100 Math-Quiz test examples by the base model's average accuracy on their
five questions, measured using eight attempts per question. The groups
are lower difficulty (above 80\%; 35 quizzes), middle (above 65\% and
up to 80\%; 35 quizzes), and higher (65\% or less; 30 quizzes).
We choose boundaries to keep group sizes similar without separating
quizzes with the same score. The groups are fixed before comparing
policies, and the models are not shown these difficulty labels.

Table~\ref{tab:math500-difficulty-budget} compares four policies at
shared response budgets of 512 and 1,024 tokens.
The trained policies use MATH12K as their training question source,
with seed 42 and 500 training steps. We evaluate the same checkpoints
at both shared response budgets using greedy decoding.
Accuracy is per question and lengths count the whole quiz response.
At 1,024 tokens, PPO-Quiz uses more tokens as quiz difficulty increases;
at 512 tokens, nearly all its responses exhaust the shared response budget.

\begin{table}[H]
\centering
\small
\setlength{\tabcolsep}{3pt}
\renewcommand{\arraystretch}{1.12}
\begin{tabular*}{\linewidth}{@{\extracolsep{\fill}}lrrrrrrr@{}}
\hline
 & \multicolumn{3}{c}{Tokens/quiz} & & \multicolumn{3}{c}{Accuracy (\%)} \\
Policy & Lower & Middle & Higher & H/L & Lower & Middle & Higher \\
\hline
\multicolumn{8}{l}{\textit{Shared response budget: 512 tokens}} \\
Base model & 508.9 & 505.8 & 503.3 & 0.99 & 26.9 & 16.6 & 10.0 \\
PPO-Single & 512.0 & 505.0 & 501.9 & 0.98 & 29.1 & 20.0 & 9.3 \\
PPO-Single + LP-0.3 & 505.4 & 489.5 & 484.1 & 0.96 & 28.6 & 14.9 & 9.3 \\
PPO-Quiz & 510.7 & 512.0 & 512.0 & 1.00 & 37.7 & 34.9 & 22.0 \\
\hline
\multicolumn{8}{l}{\textit{Shared response budget: 1,024 tokens}} \\
Base model & 985.9 & 938.3 & 910.4 & 0.92 & 48.0 & 35.4 & 19.3 \\
PPO-Single & 998.8 & 914.2 & 929.5 & 0.93 & 57.7 & 36.6 & 18.7 \\
PPO-Single + LP-0.3 & 975.7 & 852.3 & 838.9 & 0.86 & 53.1 & 37.1 & 16.7 \\
PPO-Quiz & 820.4 & 859.1 & 861.7 & 1.05 & 70.3 & 58.3 & 36.0 \\
\hline
\end{tabular*}

\caption{Math-Quiz results by quiz difficulty. H/L is the ratio of mean
tokens on higher-difficulty quizzes to those on lower-difficulty quizzes.}
\label{tab:math500-difficulty-budget}
\end{table}

\section{Transfer to single-question inference}
\label{app:single-transfer}
\setcounter{table}{0}

\paragraph{Evaluation setup.}
We evaluate the base model, PPO-Single, PPO-Quiz, GRPO-Single, and GRPO-Quiz
on all 1,319 GSM8K test questions presented individually. Single
policies train on individual GSM8K questions; Quiz policies train on
GSM8K-Quiz. Trained policies use seed 42 and are evaluated after 500 training steps.
All policies use greedy decoding and a 1,024-token response cap. The
question IDs, prompt text, and reference answers are identical across
policies. Single-question prompts retain the common instructions and
the ``Question 1'' heading, but contain no other questions competing
for the response budget. Length counts all generated response tokens.

\paragraph{Paired bootstrap confidence intervals.}
\label{app:single-transfer-bootstrap}
For each question, we subtract the comparison policy's response length
from the evaluated policy's length. The comparison policy is the base model for
Table~\ref{tab:single-transfer} and the corresponding Single policy for
direct Quiz--Single comparisons. We then create 20,000 samples by
randomly selecting 1,319 questions each time, allowing a question to
be selected more than once. We keep the results from both policies
together for each selected question. For each sample, we calculate the average
length difference. The middle 95\% of these averages gives the
confidence interval. We use the same samples to compare accuracy.

We include all questions, even when answers are incorrect or reach
the token limit. These intervals show how the results vary across
test questions for the same trained models. Table~\ref{tab:ppo-quiz-main}
separately reports variation across training runs.

\paragraph{Direct comparisons with single-question training.}
Compared with single-question training, quiz training reduces mean
response length by 27.9 tokens for PPO and 29.7 tokens for GRPO.
Observed accuracy remains similar, with differences of $-0.45$ and
$+1.21$ percentage points, respectively
(Table~\ref{tab:single-transfer}).

\begin{table}[!htbp]
\centering
\small
\setlength{\tabcolsep}{5pt}
\renewcommand{\arraystretch}{1.15}
\begin{tabular}{lrrrr}
\hline
Policy & Accuracy (\%) & Mean tokens & $\Delta$ tokens & 95\% CI \\
\hline
Base model & 84.61 & 306.29 & --- & --- \\
PPO-Single & 85.52 & 296.85 & $-9.44$ & $[-12.78,-6.30]$ \\
PPO-Quiz & 85.06 & 268.92 & $-37.38$ & $[-41.63,-33.22]$ \\
GRPO-Single & 85.44 & 296.86 & $-9.43$ & $[-13.26,-5.64]$ \\
GRPO-Quiz & 86.66 & 267.12 & $-39.17$ & $[-43.25,-35.31]$ \\
\hline
\end{tabular}
\caption{Single-question evaluation on GSM8K for training seed 42.
Tokens are the mean per response. Differences are policy minus the base model;
negative values indicate shorter responses. Confidence intervals are
paired bootstrap intervals over test questions, not across training seeds.}
\label{tab:single-transfer}
\end{table}

\paragraph{Cross-dataset single-question transfer.}
Table~\ref{tab:ood-single-transfer} extends this comparison to four
training--test pairs: policies with GSM8K as their training question
source on MATH-500 and SVAMP, and those with MATH12K as their source
on GSM8K and SVAMP. Quiz policies train on GSM8K-Quiz or Math-Quiz;
Single policies train on the corresponding individual source questions.
Quiz-trained policies reduce mean response length by approximately
5--9\% relative to their single-trained counterparts, with accuracy
differences ranging from
$-1.7$ to $+2.0$ percentage points. These results use one training seed.

\section{Cross-dataset quiz evaluation}
\label{app:cross-dataset}
\setcounter{table}{0}

We test how well models perform on quiz datasets with question sources
different from those used for training. We use the same base model and
compare PPO and GRPO trained on individual source questions (Single)
or the corresponding quiz datasets (Quiz). For the GSM8K training
question source, we evaluate on Math-Quiz and SVAMP-Quiz; for MATH12K,
we evaluate on GSM8K-Quiz and SVAMP-Quiz. Math-Quiz's training and test
splits use MATH12K and MATH-500, respectively, so its in-distribution
results are already reported in Table~\ref{tab:ppo-quiz-main}.

All models answer five-question quizzes using greedy decoding.
We allow up to 2,048 response tokens per quiz on Math-Quiz and 1,024
on GSM8K-Quiz and SVAMP-Quiz. These limits are the same for all models.
Math-Quiz has 100 test quizzes (500 questions), GSM8K-Quiz has 263
(1,315 questions), and SVAMP-Quiz has 60 (300 questions).
We report accuracy per question and count all generated tokens per quiz.
For PPO and GRPO, we report the mean and sample standard deviation
across training seeds 42, 123, and 456. We evaluate the base model once on each
test dataset.

Quiz-trained models use fewer tokens on average than single-trained
models in every comparison (Table~\ref{tab:cross-dataset}), while
matching or exceeding their mean accuracy when transferring between
GSM8K-Quiz and Math-Quiz. On SVAMP-Quiz, PPO with GSM8K as its training
question source uses about 55\% fewer tokens with similar mean accuracy
(1.0 percentage point lower). GRPO uses 54\% fewer tokens but has
4.5 points lower mean accuracy. With MATH12K as the source, PPO uses
35\% fewer tokens with similar mean accuracy (1.67 points lower).
GRPO uses 29\% fewer tokens with 2.50 points higher mean accuracy.
All changes compare the reported means.

\begin{table}[H]
\centering
\small
\setlength{\tabcolsep}{5pt}
\renewcommand{\arraystretch}{1.15}
\noindent\makebox[\linewidth][l]{\textbf{(a) Training question source: GSM8K}}\par\smallskip
\begin{tabular*}{\linewidth}{@{\extracolsep{\fill}}lrrrr@{}}
\hline
 & \multicolumn{2}{c}{Math-Quiz} & \multicolumn{2}{c}{SVAMP-Quiz} \\
Policy & Accuracy (\%) & Tokens/quiz & Accuracy (\%) & Tokens/quiz \\
\hline
Base model & $53.60$ & $1{,}403.6$ & $87.00$ & $678.3$ \\
PPO-Single & $52.53\pm3.26$ & $1{,}309.6\pm41.4$ & $86.00\pm2.85$ & $689.4\pm21.8$ \\
PPO-Quiz & $58.60\pm0.60$ & $886.7\pm82.6$ & $85.00\pm1.00$ & $311.2\pm14.6$ \\
GRPO-Single & $54.90\pm0.14$ & $1{,}333.9\pm4.4$ & $89.50\pm1.18$ & $696.3\pm20.0$ \\
GRPO-Quiz & $59.70\pm1.56$ & $1{,}012.9\pm31.0$ & $85.00\pm0.94$ & $317.4\pm8.8$ \\
\hline
\end{tabular*}
\par\medskip
\noindent\makebox[\linewidth][l]{\textbf{(b) Training question source: MATH12K}}\par\smallskip
\begin{tabular*}{\linewidth}{@{\extracolsep{\fill}}lrrrr@{}}
\hline
 & \multicolumn{2}{c}{GSM8K-Quiz} & \multicolumn{2}{c}{SVAMP-Quiz} \\
Policy & Accuracy (\%) & Tokens/quiz & Accuracy (\%) & Tokens/quiz \\
\hline
Base model & $68.06$ & $924.1$ & $87.00$ & $678.3$ \\
PPO-Single & $69.51\pm1.96$ & $904.3\pm13.4$ & $87.33\pm1.53$ & $682.7\pm5.5$ \\
PPO-Quiz & $76.17\pm0.56$ & $628.3\pm18.5$ & $85.67\pm1.20$ & $442.3\pm15.9$ \\
GRPO-Single & $69.24\pm0.91$ & $915.6\pm3.1$ & $86.67\pm0.47$ & $704.1\pm11.3$ \\
GRPO-Quiz & $76.16\pm0.91$ & $759.2\pm2.1$ & $89.17\pm0.24$ & $501.8\pm3.3$ \\
\hline
\end{tabular*}
\caption{Cross-dataset quiz evaluation. Training question source identifies
the source shared by Single and Quiz; the base model has no task-specific training.
Results for the base model on GSM8K-Quiz and Math-Quiz are reused from
Table~\ref{tab:ppo-quiz-main}.}
\label{tab:cross-dataset}
\end{table}

\section{Shared response budget at evaluation}
\label{app:budget-sweep}
\setcounter{table}{0}

We evaluate seed-42 PPO-Single and PPO-Single with LP-0.3 trained on
individual GSM8K questions, and PPO-Quiz trained on GSM8K-Quiz,
after 500 training steps. We use the same policies
with shared response budgets of 256, 512, 1,024, and 2,048 tokens.
All sixteen evaluations use identical prompt text, question mappings,
and reference answers, with greedy decoding on the 263 GSM8K-Quiz test
examples. Table~\ref{tab:budget-sweep} reports per-question accuracy
and mean recorded response length per quiz.

\begin{table}[!htbp]
\centering
\small
\setlength{\tabcolsep}{6pt}
\renewcommand{\arraystretch}{1.15}
\begin{tabular}{rlrrr}
\hline
$T$ & Policy & Accuracy (\%) & Tokens/quiz & $\geq T$ (\%) \\
\hline
256 & Base model & 14.98 & 255.7 & 95.82 \\
 & PPO-Single & 15.51 & 254.8 & 93.54 \\
 & PPO-Single + LP-0.3 & 19.16 & 255.7 & 94.30 \\
 & PPO-Quiz & 39.77 & 255.1 & 94.68 \\
\hline
512 & Base model & 34.90 & 507.9 & 90.11 \\
 & PPO-Single & 36.43 & 498.0 & 88.21 \\
 & PPO-Single + LP-0.3 & 44.26 & 510.1 & 88.59 \\
 & PPO-Quiz & 69.66 & 423.3 & 15.21 \\
\hline
1,024 & Base model & 68.06 & 924.1 & 41.44 \\
 & PPO-Single & 67.98 & 882.2 & 36.12 \\
 & PPO-Single + LP-0.3 & 76.43 & 827.1 & 14.07 \\
 & PPO-Quiz & 71.25 & 437.0 & 1.14 \\
\hline
2,048 & Base model & 75.21 & 1,037.9 & 2.28 \\
 & PPO-Single & 73.84 & 971.5 & 1.90 \\
 & PPO-Single + LP-0.3 & 77.72 & 864.2 & 1.52 \\
 & PPO-Quiz & 71.18 & 445.9 & 0.76 \\
\hline
\end{tabular}

\caption{The base model and seed-42 PPO results on GSM8K-Quiz at
different shared response budgets $T$, measured in tokens per five-question
quiz. Each entry comes from one evaluation run. The final column
shows the percentage of responses whose recorded length reaches or
exceeds $T$. It does not show why generation stopped.}
\label{tab:budget-sweep}
\end{table}

\begin{figure}[!hb]
\centering
\includegraphics[width=\linewidth]{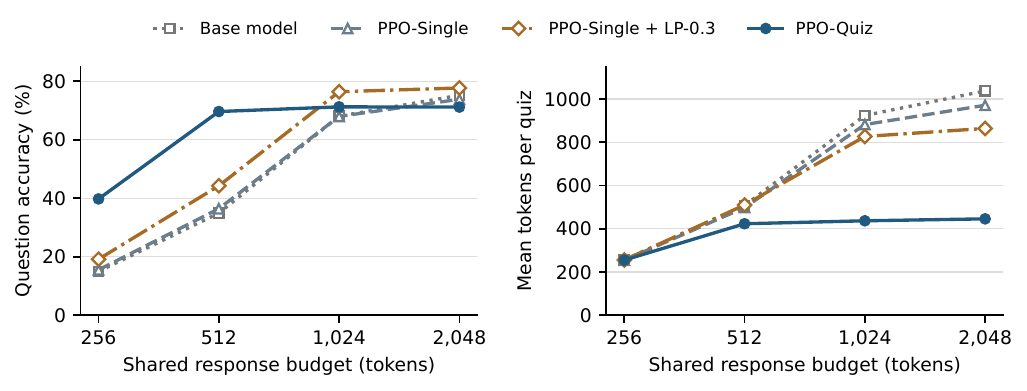}
\caption{GSM8K-Quiz accuracy and mean response length at different shared
response budgets. This separate sweep keeps each PPO policy's seed-42 checkpoint
fixed and uses the same 263 five-question quizzes at each budget.
Accuracy is per question and
length is per quiz. Appendix~\ref{app:budget-sweep} gives the evaluation
details.}
\label{fig:budget-sweep}
\end{figure}

\section{Explicit length controls and concise prompting}
\label{app:length-controls}
\setcounter{table}{0}

\paragraph{Length-penalty reward.}
Let $c(y)\in\{0,1\}$ be single-question correctness, $L(y)$ the
response length, and $T$ the training response cap. The LP reward is
\begin{equation}
R_{\mathrm{LP}}(y)=c(y)\left(1-\alpha\frac{L(y)}{T}\right).
\label{eq:lp-reward}
\end{equation}
The coefficient $\alpha$ controls the strength of the length penalty.
Larger values penalize long correct responses more. Setting $\alpha=0$
removes the length penalty. In the label LP-$a$, $a$ is the value of
$\alpha$.
The length cost applies only to correct responses; incorrect responses
receive zero reward. Length is measured by tokenizing the full response
text with the model tokenizer, without adding special tokens. We use
$T=512$ for GSM8K and $T=1{,}024$ for MATH12K. Below, we compare
different values of $\alpha$ while keeping the rest of the reward formula
unchanged.

\paragraph{L1-exact and L1-max rewards.}
We use the L1 rewards from \citet{aggarwal2025l1}, where $b$ is
the target response length:
\begin{align}
R_{\mathrm{L1\text{-}exact}}(y;b)
  &=c(y)-\lambda\lvert b-L(y)\rvert,\\
R_{\mathrm{L1\text{-}max}}(y;b)
  &=c(y)\,\operatorname{clip}_{[0,1]}
       \bigl(\lambda(b-L(y))+\delta\bigr).
\end{align}
L1-exact penalizes responses that are shorter or longer than $b$,
even when the answer is incorrect. L1-max gives incorrect answers
zero reward. For correct answers, it favors shorter responses and
keeps the reward between 0 and 1. Both methods count all tokens in
the response, as in LP.

For each training example, we sample an integer $b$ uniformly from
$[64,T]$ using seed 0. We add ``Think for $b$ tokens.'' to the prompt
and keep the target fixed throughout training.
We set $\lambda=0.0003\times4{,}000/T=1.2/T$ and $\delta=0.5$.
This gives
$\lambda=0.00234375$ for GSM8K and approximately $0.00117188$ for
MATH12K.

We train separate PPO-Single policies with L1-exact and L1-max on
individual source questions, keeping each reward formula unchanged
for all 500 updates. Both start from the base model and use each source's response
limit. The original L1 method instead trains with Exact followed by Max.
Table~\ref{tab:ppo-quiz-main} uses the same quiz prompts for all models,
without target-length instructions. This tests performance under a shared
response budget without a target length for each answer.

\paragraph{LP-0.3 across training seeds.}
Table~\ref{tab:lp03-multiseed} reports LP-0.3 results averaged over
three training seeds for each source. On GSM8K-Quiz, LP-0.3 has similar
mean accuracy to GRPO-Quiz and higher mean accuracy than PPO-Quiz in
Table~\ref{tab:ppo-quiz-main}, but generates longer responses than both.
On Math-Quiz, PPO-Quiz uses fewer tokens with higher observed mean
accuracy than LP-0.3.

\begin{table}[!htbp]
\centering
\small
\setlength{\tabcolsep}{7pt}
\renewcommand{\arraystretch}{1.15}
\begin{tabular}{llrr}
\hline
Training source & Quiz test set & Accuracy (\%) & Tokens/quiz \\
\hline
GSM8K & GSM8K-Quiz & $75.11\pm1.42$ & $861.8\pm36.2$ \\
MATH12K & Math-Quiz & $54.47\pm1.51$ & $1{,}255.5\pm29.7$ \\
\hline
\end{tabular}
\caption{PPO-Single with $\alpha=0.3$ on five-question quizzes after
500 training steps, using greedy decoding. Results are mean $\pm$
sample standard deviation across seeds 42, 123, and 456. Token limits
per quiz are 1,024 for GSM8K-Quiz and 2,048 for Math-Quiz.}
\label{tab:lp03-multiseed}
\end{table}

\paragraph{LP coefficient ablation.}
We vary the coefficient of the explicit length penalty in
single-question PPO training on GSM8K, using
$\alpha\in\{0.1,0.3,0.5,0.7,0.9\}$. Each policy is evaluated on
both individual GSM8K questions and GSM8K-Quiz test examples.
Table~\ref{tab:lp-sweep} reports accuracy and mean response length
for this coefficient sweep. Length is measured per individual
answer in single-question evaluation and per whole quiz in quiz
evaluation. This coefficient sweep uses training seed 42; the
across-seed LP-0.5 comparison is reported in
Table~\ref{tab:ppo-quiz-main}. The LP-0.3 across-seed aggregate is reported separately in
Table~\ref{tab:lp03-multiseed}.

Larger values of $\alpha$ produce shorter answers to individual
questions, but accuracy falls from 85.1\% at $\alpha=0.1$ to
68.5\% at $\alpha=0.9$. On GSM8K-Quiz, LP models that
reach at least 71.3\% accuracy use 737--923 tokens per quiz.
PPO-Quiz reaches 71.3\% accuracy using 437 tokens per quiz,
without an explicit length penalty.

\begin{table}[H]
\centering
\small
\setlength{\tabcolsep}{7pt}
\renewcommand{\arraystretch}{1.15}
\begin{tabular}{lrrrr}
\hline
 & \multicolumn{2}{c}{Single-question evaluation} & \multicolumn{2}{c}{Quiz evaluation} \\
Policy & Accuracy (\%) & Tokens/answer & Accuracy (\%) & Tokens/quiz \\
\hline
Base model & 84.6 & 306 & 68.1 & 924 \\
PPO-Quiz & 85.1 & 269 & 71.3 & 437 \\
PPO-Single + LP-0.1 & 85.1 & 272 & 73.0 & 923 \\
PPO-Single + LP-0.3 & 84.8 & 202 & 76.4 & 827 \\
PPO-Single + LP-0.5 & 83.5 & 131 & 73.9 & 737 \\
PPO-Single + LP-0.7 & 80.5 & 111 & 76.8 & 756 \\
PPO-Single + LP-0.9 & 68.5 & 66 & 69.1 & 586 \\
\hline
\end{tabular}
\caption{Length-penalty coefficient sweep with single-question evaluation
on GSM8K and quiz evaluation on GSM8K-Quiz. Accuracy is per
question; tokens count the full generated response in each format.}
\label{tab:lp-sweep}
\end{table}

\paragraph{Training-free concise prompting.}
With a concise system prompt and a shared response budget of 1,024 tokens, the base model
achieves 68.4\% accuracy on GSM8K-Quiz with a mean length of 932 tokens.
The base model with the standard prompt achieves 68.1\% with 924 tokens at the same shared response budget.
Asking for shorter answers makes little difference to accuracy or
response length here. With the standard prompt and a shared response budget
of 512 tokens, the base model achieves 34.9\% accuracy and averages 508 tokens per quiz.
Appendix~\ref{app:budget-sweep} reports results at other shared response budgets.

\paragraph{GRPO with a direct length penalty.}
We also attempted GRPO training with the same fixed length penalty
used for the PPO length-penalty control. Training was unstable:
policy KL rose sharply and mean response length collapsed from
approximately 300 to 50 tokens. The run did not yield a stable
accuracy--length operating point and is therefore excluded from
Table~\ref{tab:ppo-quiz-main}.

\section{Training and evaluation quiz sizes}
\label{app:quiz-size}
\setcounter{table}{0}

We train PPO-Quiz policies on GSM8K-Quiz variants with
$n_{\mathrm{train}}\in\{2,3,5\}$ questions per prompt and evaluate
on variants with $n_{\mathrm{eval}}\in\{2,3,5,10\}$. These variants
regroup questions from the corresponding GSM8K source split.
We report two evaluation
settings in Table~\ref{tab:quiz-size}. Panel (a) fixes the shared
response budget at 1,024 tokens, so the available tokens per question
decrease as quiz size increases. Panel (b) uses a shared response budget of
$T\approx512n_{\mathrm{eval}}/5$, rounded to whole tokens, keeping
the available budget near 102 tokens per question. Both settings
apply the shared response budget to the whole response. Panel (b) does not impose
separate caps on individual answers.

\begin{table}[!htbp]
\centering
\small
\setlength{\tabcolsep}{5pt}
\renewcommand{\arraystretch}{1.15}
\noindent\makebox[\linewidth][l]{\textbf{(a) Fixed shared response budget}}\par\smallskip
\begin{tabular*}{\linewidth}{@{\extracolsep{\fill}}lrrrr@{}}
\hline
 & $n_{\mathrm{eval}}=2$ & $n_{\mathrm{eval}}=3$ & $n_{\mathrm{eval}}=5$ & $n_{\mathrm{eval}}=10$ \\
Policy & $T=1{,}024$ & $T=1{,}024$ & $T=1{,}024$ & $T=1{,}024$ \\
\hline
Base model & 82.40 / 507 & 80.18 / 675 & 68.06 / 924 & 35.42 / 963 \\
PPO-Single & 82.17 / 500 & 77.07 / 644 & 67.98 / 882 & 32.06 / 858 \\
PPO-Quiz ($n_{\mathrm{train}}=2$) & 83.54 / 364 & 81.09 / 472 & 75.36 / 696 & 54.20 / 1,014 \\
PPO-Quiz ($n_{\mathrm{train}}=3$) & 80.65 / 311 & 80.03 / 367 & 73.23 / 532 & 53.39 / 897 \\
PPO-Quiz ($n_{\mathrm{train}}=5$) & 81.11 / 312 & 79.27 / 349 & 71.25 / 437 & 53.66 / 687 \\
\hline
\end{tabular*}
\par\medskip
\noindent\makebox[\linewidth][l]{\textbf{(b) Approximately fixed budget per question}}\par\smallskip
\begin{tabular*}{\linewidth}{@{\extracolsep{\fill}}lrrrr@{}}
\hline
 & $n_{\mathrm{eval}}=2$ & $n_{\mathrm{eval}}=3$ & $n_{\mathrm{eval}}=5$ & $n_{\mathrm{eval}}=10$ \\
Policy & $T=205$ & $T=307$ & $T=512$ & $T=1{,}024$ \\
\hline
Base model & 19.04 / 205 & 28.40 / 307 & 34.90 / 508 & 35.42 / 963 \\
PPO-Single & 17.22 / 205 & 28.93 / 303 & 36.43 / 498 & 32.06 / 858 \\
PPO-Quiz ($n_{\mathrm{train}}=5$) & 45.75 / 204 & 65.53 / 293 & 69.66 / 423 & 53.66 / 687 \\
\hline
\end{tabular*}
\caption{Quiz-size experiments on GSM8K-Quiz variants. Each cell reports
per-question accuracy (\%) / mean tokens per whole response.
The shared response budget $T$ is shown for every evaluation column.
The $n_{\mathrm{eval}}=10$ column uses the same budget in both panels.}
\label{tab:quiz-size}
\end{table}

At a fixed shared response budget, policies trained with two or three questions
also transfer to larger quizzes. The two-question-trained policy
has the highest reported accuracy on five-question evaluation,
so matching the training size to the evaluation size is not always
best. With a fixed shared response budget during training, larger quizzes leave fewer
tokens available per question. The results reflect both changes, so
they do not show the effect of quiz size alone.

\begin{table}[!htbp]
\centering
\small
\setlength{\tabcolsep}{2pt}
\renewcommand{\arraystretch}{1.15}
\begin{tabular*}{\linewidth}{@{\extracolsep{\fill}}lrrrrrrrrrr@{}}
\hline
Policy & Q1 & Q2 & Q3 & Q4 & Q5 & Q6 & Q7 & Q8 & Q9 & Q10 \\
\hline
Base model & 81.7 & 76.3 & 67.9 & 56.5 & 42.7 & 20.6 & 6.9 & 1.5 & 0.0 & 0.0 \\
PPO-Quiz ($n_{\mathrm{train}}=2$) & 81.7 & 80.9 & 67.2 & 62.6 & 61.1 & 59.5 & 54.2 & 41.2 & 27.5 & 6.1 \\
PPO-Quiz ($n_{\mathrm{train}}=5$) & 71.0 & 58.0 & 54.2 & 51.9 & 49.6 & 48.1 & 51.1 & 55.0 & 52.7 & 45.0 \\
\hline
\end{tabular*}
\caption{Accuracy (\%) at each question position on 131 ten-question GSM8K
quizzes with a shared response budget of 1,024 tokens. All policies answer
the same quizzes. Both PPO-Quiz policies use training seed 42.}
\label{tab:ten-question-positions}
\end{table}

\section{Additional models}
\label{app:additional-models}
\setcounter{table}{0}

We also test PPO training on GSM8K-Quiz with
DeepSeek-R1-Distill-Qwen-1.5B (DeepSeek-distill) and Llama-3.2-3B-Instruct.
Table~\ref{tab:additional-models} compares each quiz-trained model
with its base model. For DeepSeek, we also compare against PPO-Single
and PPO-Single with LP-0.3, trained on individual GSM8K questions.
All models answer GSM8K-Quiz test examples
using greedy decoding, with a shared response budget of 1,024 tokens
per quiz. Accuracy is measured per question, and response length
counts all tokens generated for the quiz.

Compared with the base model, PPO-Quiz reduces DeepSeek token use by
about 57\%, with mean accuracy 7.9 percentage points higher. For Llama,
token use falls by about 52\% with similar observed accuracy
(1.7 percentage points higher). On DeepSeek, PPO-Quiz also generates
shorter responses than PPO-Single and LP-0.3 without reducing mean
quiz accuracy.
Appendix~\ref{app:deepseek-distributions} reports results for both
models on individual questions.

\begin{table}[H]
\centering
\small
\setlength{\tabcolsep}{5pt}
\renewcommand{\arraystretch}{1.15}
\begin{tabular*}{\linewidth}{@{\extracolsep{\fill}}llrr@{}}
\hline
Model & Policy & Accuracy (\%) & Tokens/quiz \\
\hline
DeepSeek-distill & Base model & 53.5 & 992 \\
 & PPO-Single & 53.0 & 558 \\
 & PPO-Single + LP-0.3 & 46.9 & 448 \\

 & PPO-Quiz & 61.4 & 428 \\
\hline
Llama-3.2-3B & Base model & 61.5 & 871 \\
 & PPO-Quiz & 63.2 & 416 \\
\hline
\end{tabular*}
\caption{GSM8K-Quiz results for DeepSeek-distill and
Llama-3.2-3B-Instruct. Trained models use seed 42. DeepSeek PPO models
are evaluated after 500 training steps on 263 quizzes.}
\label{tab:additional-models}
\end{table}

\section{Quiz-position and answer diagnostics}
\label{app:position-diagnostics}
\setcounter{table}{0}

\begin{figure}[!htbp]
\centering
\includegraphics[width=\linewidth]{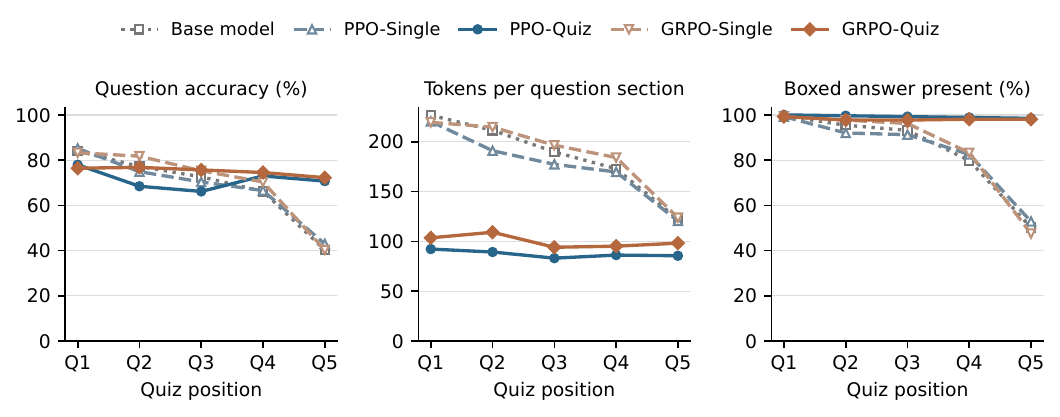}
\caption{Accuracy, response length, and frequency of boxed answers
at each question position on GSM8K-Quiz. All models answer the same 263
five-question quizzes using greedy decoding and a shared response budget
of 1,024 tokens. Trained models use seed 42. Single and Quiz refer to
training on individual questions and quizzes, respectively.}
\label{fig:position-diagnostics-gsm8k}
\end{figure}

Figure~\ref{fig:position-diagnostics} shows results for policies with
MATH12K as their training question source on 100 Math-Quiz test examples
(500 questions), with a shared response budget of 2,048 tokens. Figure~\ref{fig:position-diagnostics-gsm8k}
shows results for policies with GSM8K as their training question source
on 263 GSM8K-Quiz test examples
(1,315 questions), with a shared response budget of 1,024 tokens. All models, including
the base model, use greedy decoding and answer the same quizzes within each
dataset. The trained models use seed 42. Table~\ref{tab:ppo-quiz-main}
separately reports results across multiple training seeds.

On GSM8K-Quiz, quiz-trained models give a boxed answer to the fifth
question (Q5) in about 98\% of quizzes. The base model and models trained on
single questions do so in 48--53\% of quizzes. Q5 accuracy is
71--72\% for quiz-trained models and 40--43\% for these baselines.
Models trained on single questions are more accurate on some earlier
questions, but quiz training raises overall accuracy by 3.3 percentage
points for PPO and 4.9 points for GRPO.

\paragraph{Token counts by question.}
For both datasets, we split each response using the Question-$i$ or
Q$i$ headings recognized by the evaluation code. Each section starts
at its heading and ends at the next heading or the end of the response.
If a question heading is missing, its token count is zero. Text before
the first heading is counted as unassigned. If no headings are found,
the entire response is unassigned.

We tokenize the full response once and assign each token to the section
where it begins. The counts include headings, answers, and formatting.
Adding the section counts and unassigned tokens gives the full response
length before rounding. The tables and analyses below focus on GSM8K-Quiz.

\begin{table}[!htbp]
\centering
\small
\setlength{\tabcolsep}{4pt}
\renewcommand{\arraystretch}{1.15}
\begin{tabular*}{\linewidth}{@{\extracolsep{\fill}}lrrrrrrr@{}}
\hline
Policy & Q1 & Q2 & Q3 & Q4 & Q5 & Unassigned & Total \\
\hline
Base model & 226.7 & 211.6 & 189.9 & 173.0 & 122.3 & 0.5 & 924.1 \\
PPO-Single & 220.5 & 191.1 & 177.4 & 169.8 & 120.6 & 2.8 & 882.2 \\
PPO-Quiz & 92.4 & 89.4 & 83.2 & 86.3 & 85.7 & 0.0 & 437.0 \\
GRPO-Single & 219.6 & 214.8 & 196.6 & 184.2 & 123.9 & 9.2 & 948.4 \\
GRPO-Quiz & 103.6 & 109.2 & 94.2 & 95.3 & 98.3 & 0.0 & 500.6 \\
\hline
\end{tabular*}

\caption{Mean response tokens at each position on GSM8K-Quiz,
with a shared response budget of 1,024 tokens. Averages include all
263 quizzes, with zero tokens for missing question sections. Totals
include unassigned tokens and may differ slightly from the sum of the
displayed values because of rounding.}
\label{tab:position-tokens}
\end{table}

With this shared response budget, the base model and the single-trained policies spend approximately
220--227 tokens on Q1, with progressively shorter later sections.
The quiz-trained policies use approximately 83--109 tokens per section.
These position averages include incomplete responses; variation across
positions is distinct from the question-difficulty effects studied in
Section~\ref{sec:exp:allocation}.

\paragraph{Question headings and boxed answers.}
Table~\ref{tab:position-rates} reports whether each answer is correct,
whether it is boxed, and whether its question heading is present.
We count a boxed answer when the question section contains a nonempty
\texttt{\textbackslash boxed\{\ldots\}} expression with matching braces.
If a response has exactly five boxes but no question headings, we assign
the boxes to Q1--Q5 in order. This is needed for one Math-Quiz PPO-Single
response and none of the GSM8K-Quiz responses.
The evaluation scorer can mark an answer as correct even if it is not
boxed.

\begin{table}[!htbp]
\centering
\small
\setlength{\tabcolsep}{4pt}
\renewcommand{\arraystretch}{1.08}
\begin{tabular*}{\linewidth}{@{\extracolsep{\fill}}llrrrrr@{}}
\hline
Policy & Measure (\%) & Q1 & Q2 & Q3 & Q4 & Q5 \\
\hline
Base model & Accuracy & 84.0 & 77.2 & 72.6 & 66.2 & 40.3 \\
 & Boxed answer & 99.6 & 95.4 & 93.2 & 79.8 & 50.2 \\
 & Heading detected & 100.0 & 97.7 & 95.1 & 93.2 & 79.5 \\
\hline
PPO-Single & Accuracy & 85.2 & 74.9 & 70.3 & 66.5 & 43.0 \\
 & Boxed answer & 99.2 & 92.0 & 91.3 & 82.5 & 52.9 \\
 & Heading detected & 100.0 & 93.5 & 92.4 & 91.6 & 82.5 \\
\hline
PPO-Quiz & Accuracy & 77.9 & 68.4 & 66.2 & 73.0 & 70.7 \\
 & Boxed answer & 100.0 & 99.6 & 99.2 & 98.9 & 98.5 \\
 & Heading detected & 100.0 & 100.0 & 99.6 & 99.2 & 98.9 \\
\hline
GRPO-Single & Accuracy & 83.3 & 81.7 & 75.3 & 70.3 & 40.3 \\
 & Boxed answer & 99.2 & 97.7 & 96.2 & 83.3 & 47.5 \\
 & Heading detected & 100.0 & 99.6 & 98.5 & 97.0 & 82.5 \\
\hline
GRPO-Quiz & Accuracy & 76.4 & 76.8 & 75.7 & 74.5 & 72.2 \\
 & Boxed answer & 99.2 & 97.7 & 97.7 & 98.1 & 98.1 \\
 & Heading detected & 100.0 & 99.2 & 98.1 & 98.1 & 98.1 \\
\hline
\end{tabular*}

\caption{Accuracy and the percentages of responses with boxed answers
or question headings at each position on GSM8K-Quiz,
with a shared response budget of 1,024 tokens. All percentages use the same
263 quizzes for every policy, including responses with missing headings
or boxes.}
\label{tab:position-rates}
\end{table}

\begin{figure}[!htbp]
\centering
\includegraphics[width=\linewidth]{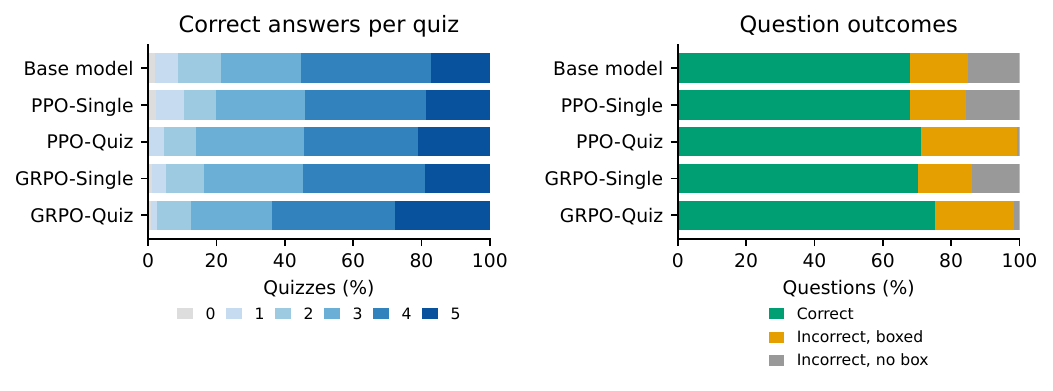}
\caption{Number of correct answers per quiz (left) and counts of correct
and incorrect answers (right) on GSM8K-Quiz, with a
shared response budget of 1,024 tokens. Correct answers are counted whether
or not they are boxed. Incorrect answers are split into those with and
without a box. Results use the same responses as
Figure~\ref{fig:position-diagnostics-gsm8k}.}
\label{fig:quiz-outcomes}
\end{figure}

\paragraph{Quiz scores and answer outcomes.}
Figure~\ref{fig:quiz-outcomes} reports the number of correct answers per
quiz and a question-level decomposition. Each question is first assigned
its saved correctness label; incorrect questions are then separated by
whether a boxed answer was detected. These categories sum to all
1,315 questions. The number of incorrect questions without a detected
box falls from 200 for the base model to 10 for PPO-Quiz and 23 for GRPO-Quiz.
The corresponding single-trained policies have 204 and 183 such cases.
An answer may lack a box because of its formatting or because it is
unfinished. A missing box alone does not show that the response was
cut off by the token limit.

\paragraph{Which failures of the base model are recovered?}
We compare the base model's answers to the same 1,315 GSM8K questions when asked
individually and as GSM8K-Quiz examples. We match the questions by checking
their
text and reference answers. Both evaluations allow up to 1,024 response
tokens, but this limit covers one question in the individual setting
and all five questions in the quiz setting. The base model answers 847 questions
correctly in both settings, 265 only when asked individually, and 48
only in quizzes. It answers the remaining 155 incorrectly in both.

We then look at the questions the base model gets wrong in quizzes.
Table~\ref{tab:failure-pools} shows how often each trained policy answers
these correctly. We separate the 265 questions that the base model can answer
individually from the 155 that it gets wrong in both settings.

\begin{table}[!htbp]
\centering
\small
\setlength{\tabcolsep}{7pt}
\renewcommand{\arraystretch}{1.15}
\begin{tabular}{lrrr}
\hline
 & \multicolumn{2}{c}{Base model failure subset} & \\
Policy & \shortstack{Correct alone,\\incorrect in quiz} & \shortstack{Incorrect in\\both formats} & Ratio \\
\hline
PPO-Single & 90/265 (34.0\%) & 16/155 (10.3\%) & $3.29\times$ \\
PPO-Quiz & 165/265 (62.3\%) & 24/155 (15.5\%) & $4.02\times$ \\
GRPO-Single & 101/265 (38.1\%) & 26/155 (16.8\%) & $2.27\times$ \\
GRPO-Quiz & 179/265 (67.5\%) & 30/155 (19.4\%) & $3.49\times$ \\
\hline
\end{tabular}

\caption{Performance on questions the base model answers incorrectly in GSM8K-Quiz.
The response limit is 1,024 tokens per five-question quiz and
per question when the base model answers individually. Each entry shows correct
answers out of the group total, followed by the percentage. The ratio
divides the first group's accuracy by the second's, using values before
rounding. Every policy is evaluated on the same two groups of questions.}
\label{tab:failure-pools}
\end{table}

PPO-Quiz and GRPO-Quiz correctly answer 62.3\% and 67.5\% of the
265 questions that the base model answers correctly only when asked individually.
For the 155 questions the base model gets wrong in both settings, the rates are
15.5\% and 19.4\%. Both quiz-trained policies therefore do better on
questions that the base model can already answer individually. This comparison
alone cannot tell us whether the gains come from better math skills or
better use of the available tokens.

\begin{figure}[!htbp]
\centering
\includegraphics[width=\linewidth]{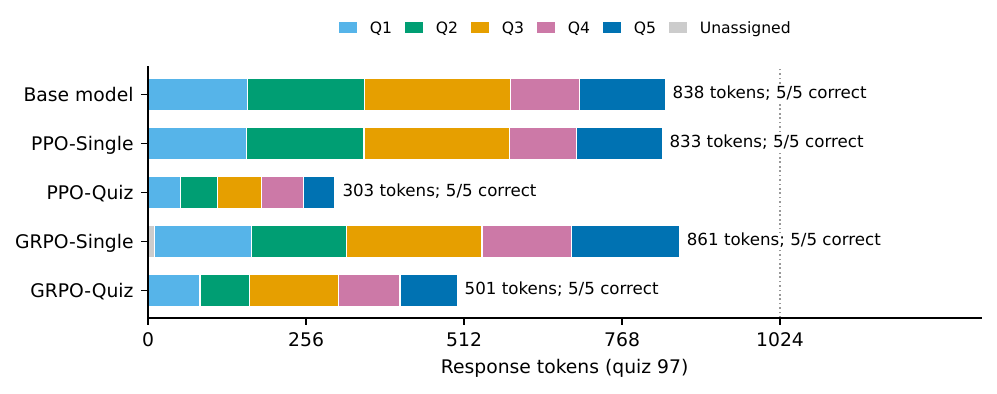}
\caption{Tokens used for each question in one GSM8K-Quiz test example.
Each bar segment shows the tokens assigned to a question, counted as
in Table~\ref{tab:position-tokens}. The dotted line marks the shared
response budget of 1,024 tokens. All policies answer all five questions
correctly.}
\label{fig:quiz-example}
\end{figure}

\paragraph{Illustrative quiz.}
Figure~\ref{fig:quiz-example} shows the question-section lengths for
GSM8K-Quiz test example 97 (original question indices 485--489). With a
shared response budget of 1,024 tokens, all five
policies answer all five questions correctly. PPO-Quiz uses 303 tokens
and GRPO-Quiz 501, compared with 833--861 for the other policies.
This example illustrates differences in response length on a fixed
quiz; the aggregate evidence is reported above.

\section{Single-question evaluation on additional models}
\label{app:deepseek-distributions}
\setcounter{table}{0}

\paragraph{DeepSeek at different response limits.}
We compare the base model, PPO-Single, PPO-Single with length penalty 0.3,
and PPO-Quiz for DeepSeek-R1-Distill-Qwen-1.5B.
All four policies answer the same 1,319 GSM8K test questions individually,
using greedy decoding at response limits of 256, 512, 1,024, and
2,048 tokens. Each trained policy uses one seed-42 checkpoint across all limits.

After answering the supplied question, some responses continue with
further model-generated questions and answers, increasing full-generation
length. We measure
accuracy and first-answer length using only the text before a
``Question 2'', ``Q2'', or ``Q.2'' heading, if one appears.
Table~\ref{tab:deepseek-lengths} also reports the full response length,
including any additional questions and answers.

\begin{figure}[!htbp]
\centering
\includegraphics[width=.9\linewidth]{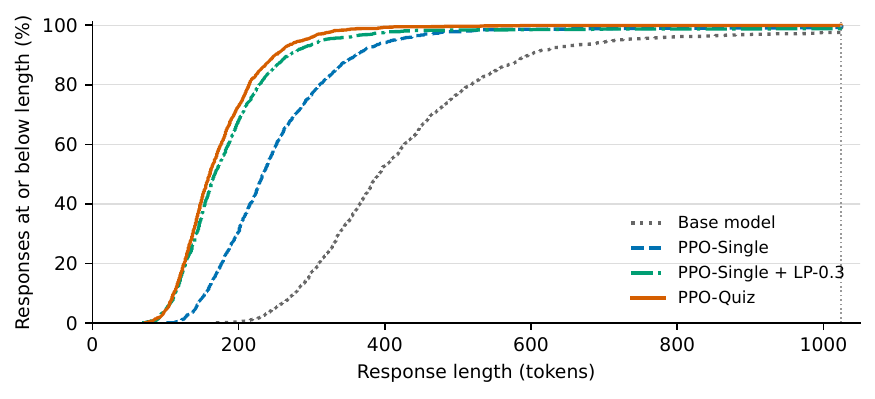}
\caption{First-answer lengths for DeepSeek on 1,319 individual GSM8K
questions with a 1,024-token response limit. Each curve shows the
percentage of first answers at or below the length on the horizontal
axis. The dotted line marks the response limit.}
\label{fig:deepseek-lengths}
\end{figure}

PPO-Quiz's first answers average 169--176 tokens across the four limits.
Accuracy is 71.1\% at 256 tokens and 74.6--75.0\% at 512--2,048 tokens.
Full responses become longer as the limit increases because they can include
additional questions. Figure~\ref{fig:deepseek-lengths} shows how
first-answer lengths vary at the 1,024-token limit.

\begin{table}[!htbp]
\centering
\small
\setlength{\tabcolsep}{4pt}
\renewcommand{\arraystretch}{1.15}
\begin{tabular*}{\linewidth}{@{\extracolsep{\fill}}rlrrr@{}}
\hline
 & & & \multicolumn{2}{c}{Mean tokens} \\
Response cap & Policy & Accuracy (\%) & First answer & Full generation \\
\hline
256 & Base model & 12.0 & 255 & 255 \\
 & PPO-Single & 58.8 & 219 & 219 \\
 & PPO-Single + LP-0.3 & 73.2 & 175 & 175 \\
 & PPO-Quiz & 71.1 & 169 & 253 \\
\hline
512 & Base model & 65.4 & 396 & 397 \\
 & PPO-Single & 81.3 & 249 & 249 \\
 & PPO-Single + LP-0.3 & 78.0 & 185 & 185 \\
 & PPO-Quiz & 75.0 & 173 & 457 \\
\hline
1{,}024 & Base model & 75.1 & 428 & 429 \\
 & PPO-Single & 81.6 & 254 & 254 \\
 & PPO-Single + LP-0.3 & 78.3 & 192 & 192 \\
 & PPO-Quiz & 75.0 & 174 & 757 \\
\hline
2{,}048 & Base model & 75.5 & 448 & 450 \\
 & PPO-Single & 81.6 & 260 & 260 \\
 & PPO-Single + LP-0.3 & 78.6 & 201 & 201 \\
 & PPO-Quiz & 74.6 & 176 & 1{,}240 \\
\hline
\end{tabular*}

\caption{DeepSeek results on 1,319 individual GSM8K questions at
different response limits. Accuracy is based on the answer to the
original question. Length is shown for this answer and for the full
response, which includes any extra questions and answers. All questions
are included in the results. Trained models use seed 42. Accuracy is
rounded to one decimal place and average lengths to whole tokens.}
\label{tab:deepseek-lengths}
\end{table}

\paragraph{Questions the base model gets right or wrong.}
At the 1,024-token response limit, the DeepSeek base model answers 991 test
questions correctly and 328 incorrectly.
Table~\ref{tab:deepseek-base-subsets} compares mean first-answer lengths
for these two groups. The groups are fixed for every policy, regardless
of whether it answers correctly.
Every policy uses more tokens on questions that the base model gets wrong.
This grouping is based on one answer from the base model per question, generated with
greedy decoding. The difficulty analysis in
Section~\ref{sec:exp:allocation} uses eight answers from the base model per question
and accounts for where each question appears in the quiz.

\begin{table}[!htbp]
\centering
\small
\setlength{\tabcolsep}{9pt}
\renewcommand{\arraystretch}{1.15}
\begin{tabular}{lrr}
\hline
Policy & Base model correct & Base model incorrect \\
\hline
Base model & 407.3 & 492.0 \\
PPO-Single & 237.2 & 305.1 \\
PPO-Single + LP-0.3 & 181.1 & 224.1 \\
PPO-Quiz & 170.2 & 186.6 \\
\hline
\end{tabular}

\caption{Mean first-answer lengths for DeepSeek on individual GSM8K
questions with a 1,024-token response limit. Questions are grouped by
whether the base model answers correctly. All policies use the same groups.}
\label{tab:deepseek-base-subsets}
\end{table}

\paragraph{Llama single-question results.}
On individual GSM8K questions, Llama-3.2-3B-Instruct PPO-Quiz averages
118 response tokens compared with 250 for the base model, with accuracies of
72.9\% and 76.8\%, respectively. Both use greedy decoding with a
1,024-token response limit.

\section{Quiz results by training seed}
\label{app:quiz-seeds}
\setcounter{table}{0}

Tables~\ref{tab:gsm8k-seeds} and~\ref{tab:math-seeds} give the results
for each training seed used in Table~\ref{tab:ppo-quiz-main}. We compute the
mean and sample standard deviation across seeds before rounding. The base
model has no additional training, so it has a single result.

\begin{table}[!h]
\centering
\small
\setlength{\tabcolsep}{2pt}
\renewcommand{\arraystretch}{1.25}
\begin{tabular*}{\linewidth}{@{\extracolsep{\fill}}lrrrr@{}}
\hline
Method & Seed 42 & Seed 123 & Seed 456 & Mean $\pm$ SD \\
\hline
Base model & \multicolumn{3}{c}{68.06 / 924.1} & --- \\
\hline
PPO-Single & 67.98 / 882.2 & 71.33 / 925.0 & 72.32 / 907.3 & $70.54\pm2.27$ / $904.8\pm21.5$ \\
PPO-Quiz & 71.25 / 437.0 & 71.33 / 474.8 & 73.61 / 463.6 & $72.07\pm1.34$ / $458.5\pm19.4$ \\
PPO-Single + LP-0.5 & 73.92 / 737.1 & 65.93 / 605.4 & 65.10 / 610.5 & $68.31\pm4.87$ / $651.0\pm74.6$ \\
PPO-Single + L1-exact & 69.81 / 937.0 & 70.19 / 917.4 & 71.25 / 901.0 & $70.42\pm0.75$ / $918.4\pm18.1$ \\
PPO-Single + L1-max & 76.65 / 776.7 & 75.29 / 654.0 & 70.11 / 617.4 & $74.02\pm3.45$ / $682.7\pm83.4$ \\
GRPO-Single & 70.19 / 948.4 & 70.57 / 935.5 & 73.16 / 909.0 & $71.31\pm1.61$ / $931.0\pm20.1$ \\
GRPO-Quiz & 75.13 / 500.6 & 74.98 / 534.3 & 73.69 / 492.2 & $74.60\pm0.79$ / $509.0\pm22.3$ \\
\hline
\end{tabular*}
\caption{GSM8K-Quiz results for each training seed. Each cell reports
per-question accuracy (\%) / mean tokens per quiz. Evaluation uses 1,315
questions with a 1,024-token shared response budget.}
\label{tab:gsm8k-seeds}
\end{table}

\begin{table}[!h]
\centering
\small
\setlength{\tabcolsep}{2pt}
\renewcommand{\arraystretch}{1.25}
\begin{tabular*}{\linewidth}{@{\extracolsep{\fill}}lrrrr@{}}
\hline
Method & Seed 42 & Seed 123 & Seed 456 & Mean $\pm$ SD \\
\hline
Base model & \multicolumn{3}{c}{53.60 / 1,403.6} & --- \\
\hline
PPO-Single & 53.60 / 1,309.8 & 56.80 / 1,302.7 & 52.00 / 1,267.6 & $54.13\pm2.44$ / $1{,}293.4\pm22.6$ \\
PPO-Quiz & 59.40 / 949.1 & 60.80 / 930.7 & 57.60 / 869.5 & $59.27\pm1.60$ / $916.4\pm41.7$ \\
PPO-Single + LP-0.5 & 54.40 / 1,311.0 & 55.20 / 1,323.8 & 55.40 / 1,356.0 & $55.00\pm0.53$ / $1{,}330.3\pm23.2$ \\
PPO-Single + L1-exact & 55.60 / 1,391.2 & 53.40 / 1,344.5 & 50.40 / 1,294.3 & $53.13\pm2.61$ / $1{,}343.3\pm48.5$ \\
PPO-Single + L1-max & 51.40 / 1,278.6 & 57.40 / 1,329.1 & 57.20 / 1,290.1 & $55.33\pm3.41$ / $1{,}299.3\pm26.5$ \\
GRPO-Single & 51.60 / 1,297.8 & 55.40 / 1,335.2 & 52.40 / 1,339.5 & $53.13\pm2.00$ / $1{,}324.2\pm22.9$ \\
GRPO-Quiz & 64.00 / 1,134.6 & 64.20 / 1,132.4 & 63.80 / 1,096.9 & $64.00\pm0.20$ / $1{,}121.3\pm21.1$ \\
\hline
\end{tabular*}
\caption{Math-Quiz results for each training seed. Each cell reports
per-question accuracy (\%) / mean tokens per quiz. Evaluation uses 500
questions with a 2,048-token shared response budget.}
\label{tab:math-seeds}
\end{table}

\end{document}